\pdfoutput=1
\documentclass[letterpaper,logo=all,scheme=1,twocolumn,cvpr]{intelligoarxiv}
\setcitestyle{numbers,square}  

\newcommand{\ourmethod}{MemTrace\xspace}
\newcommand{\ourbenchmark}{EPIC-VOSTRA\xspace}
\newcommand{\ourtask}{VOSTRA\xspace}
\newcommand{\suppmat}{\textit{Supp.~Mat.}}

\usepackage{xcolor}
\usepackage{enumitem}
\usepackage{booktabs}
\usepackage[table]{xcolor}   
\usepackage{pifont}
\usepackage{wasysym}
\definecolor{poColor}{HTML}{2F6FDB}   
\definecolor{stColor}{HTML}{E07B39}   

\definecolor{moomCream}{HTML}{F3E5C8}
\definecolor{moomMint}{HTML}{B9D8D0}
\definecolor{moomPink}{HTML}{D9A5B6}
\definecolor{moomBlue}{HTML}{8EADB9}
\definecolor{moomOlive}{HTML}{B6C58C}
\definecolor{moomInk}{HTML}{2D3A40}
\definecolor{moomBlueD}{HTML}{5F8796}
\definecolor{moomPinkD}{HTML}{B56F88}
\definecolor{moomGrey}{HTML}{B8B1A2}
\newcommand{\cmark}{\textcolor{moomBlueD}{\ding{51}}}
\newcommand{\xmark}{\textcolor{moomGrey}{--}}
\newcommand{\pmark}{\textcolor{moomPinkD}{\LEFTcircle}}

\usepackage{fontawesome5}

\usepackage{tikz}
\usepackage{xcolor}

\definecolor{stage1}{HTML}{9EB7C3} 
\definecolor{stage2}{HTML}{EEE2C2} 
\definecolor{stage3}{HTML}{D6ABBC} 

\newcommand{\stageicon}[1]{%
    \tikz[baseline=(n.base)]{
        \node[
            circle,
            fill=stage#1,
            minimum size=1.35em,
            inner sep=0pt,
            font=\sffamily\bfseries\scriptsize,
            text=black!80
        ] (n) {#1};
    }%
}

\newcommand{\video}{\mathcal V}                 
\newcommand{\img}{I}                            
\newcommand{\numframes}{T}                      
\newcommand{\ingr}{c}                           
\newcommand{\ingrset}{\mathcal C}               
\newcommand{\stvar}{s}                          
\newcommand{\stateset}{\mathcal S}              
\newcommand{\activestates}{\mathcal S^{+}}      
\newcommand{\mask}{M}                           
\newcommand{\predmask}{\hat M}                  
\newcommand{\annframes}{\mathcal T}             
\newcommand{\model}{f}                          

\providecommand{\argmax}{\operatorname*{arg\,max}}  
\newcommand{\presscore}{p}                       

\newcommand{\posframes}{\mathcal P}              
\newcommand{\anchorframe}{t_{\mathrm a}}         
\newcommand{\uniform}{\operatorname{Uniform}}    

\newcommand{\numslots}{K}                        
\newcommand{\qual}{\rho}                         
\newcommand{\regfeat}{\mathbf a}                 
\newcommand{\candmask}{\hat R}                   
\newcommand{\iou}{\operatorname{IoU}}            
\newcommand{\simscore}{k}                        
\newcommand{\simweight}{\beta}                   
\newcommand{\statedist}{\boldsymbol\pi}          
\newcommand{\candset}{\mathcal U}                
\newcommand{\memset}{\mathcal B}                 
\newcommand{\curfeat}{\mathbf f}                 
\newcommand{\memtok}{\mathbf h}                  
\newcommand{\Wq}{\mathbf W_{\mathrm Q}}          
\newcommand{\Wk}{\mathbf W_{\mathrm K}}          
\newcommand{\featdim}{d}                         
\newcommand{\logit}{\ell}                        
\newcommand{\reliab}{\kappa}                     
\newcommand{\reliabeps}{\epsilon}                
\newcommand{\retfeat}{\mathbf r}                 
\newcommand{\gate}{\mathcal G}                   

\newcommand{\loss}{\mathcal L}                     
\newcommand{\predset}{\hat{\mathcal M}}              
\newcommand{\presframes}{\mathcal F^{+}}             
\newcommand{\absframes}{\mathcal F^{-}}              
\newcommand{\negweight}{\alpha}                   
\newcommand{\qualweight}{\lambda}                

\definecolor{cvprblue}{rgb}{0.21,0.49,0.74}
\usepackage{booktabs}
\usepackage{graphicx}
\usepackage{multirow}
\usepackage{caption}
\usepackage{colortbl,xspace}
\usepackage[most]{tcolorbox}

\def\confName{CVPR}
\def\confYear{2027}
\definecolor{lightgreen}{RGB}{80,180,80}
\DeclareRobustCommand{\inlineColorbox}[2]{%
  \begingroup
  \setlength{\fboxsep}{0pt}%
  \colorbox{#1}{\strut\hspace{1pt}#2\hspace{1pt}}%
  \endgroup
}

\newcommand{\ymark}{\textcolor{lightgreen}{\ding{51}}}
\newcommand{\nmark}{\textcolor{red!75}{\ding{55}}}
\colorlet{spatial}{moomCream!80}
\colorlet{temporal}{moomBlue!40}
\colorlet{spatiotemporal}{moomPink!40}
\definecolor{panelgray}{gray}{0.93}
\definecolor{lightgray}{gray}{0.95}

\title{\raisebox{-0.2em}{\includegraphics[height=1.1em]{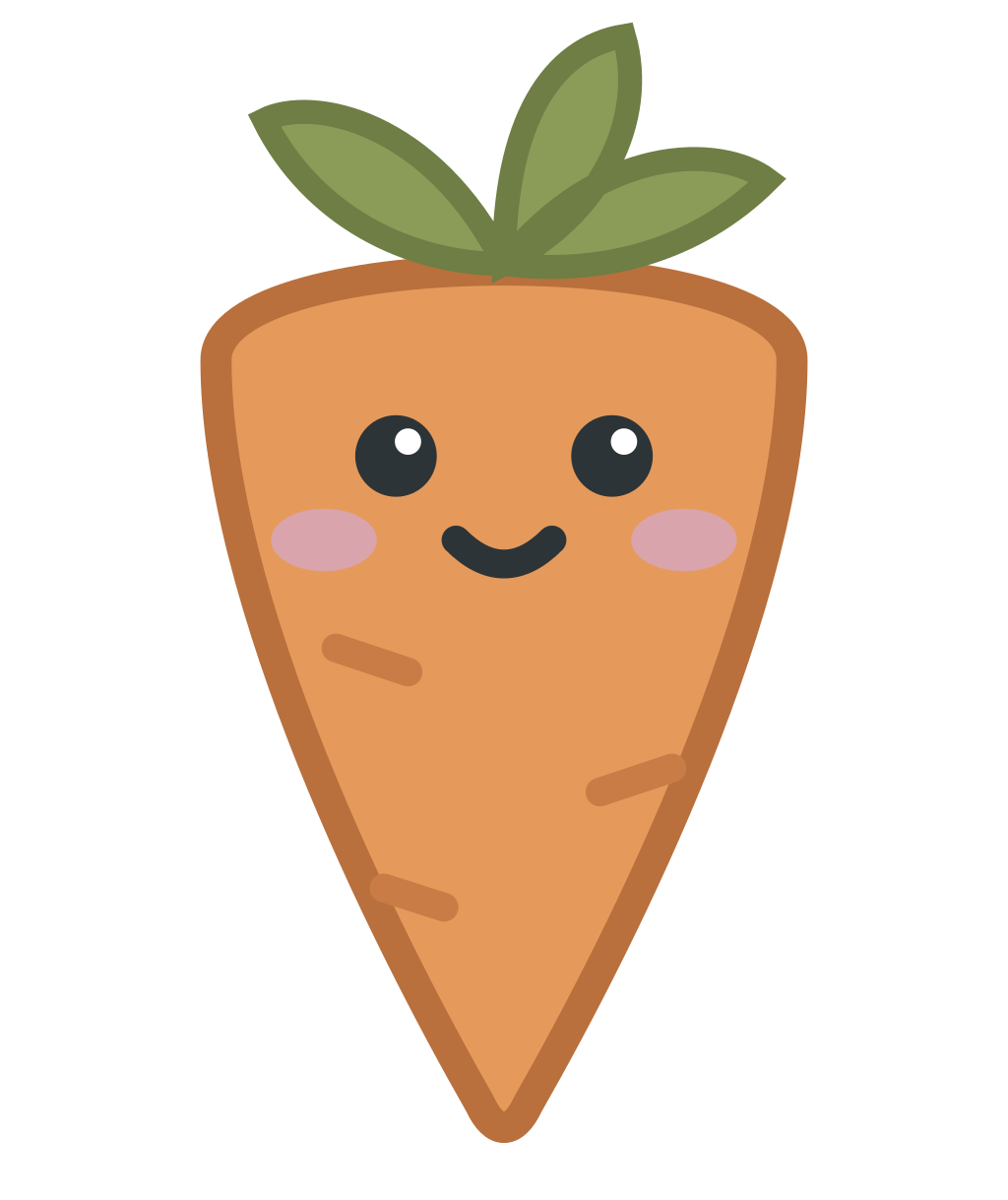}}From Carrot to Soup: Tracing Ingredients Across Long Procedural Videos}

\author[1]{Qiuyu Kong}
\author[2,\textdagger]{Zanxi Ruan}
\authornote{\textdagger}{Corresponding author.}
\correspondingauthor{\href{mailto:zanxi.ruan@univr.it}{zanxi.ruan@univr.it}}
\paperurl{https://intelligolabs.github.io/epic-vostra}
\author[2,3]{Marco Cristani}
\author[4]{Yiming Wang}
\affil[1]{Sapienza University of Rome}
\affil[2]{University of Verona}
\affil[3]{Reykjavik University}
\affil[4]{Fondazione Bruno Kessler}
\authoremails{qiuyu.kong@uniroma1.it, zanxi.ruan@univr.it, marco.cristani@univr.it, ywang@fbk.eu}

\begin{document}
\begin{abstract}
Cooking is a long procedure that progressively transforms ingredients. Knowing where an ingredient is and in what state at any moment is essential for procedural understanding and food safety, \eg, determining whether an allergen has ended up in a dish. This requires tracing its presence and state through visual evidence, even when it becomes part of a mixture or loses its recognizable appearance.
We formalize ingredient tracing as \textit{Video Object Segmentation and Tracing (\ourtask)}. Given a long, untrimmed video and a target ingredient (\eg, \textit{carrot}), a model must segment all regions containing it in every frame and recognize their states, \eg, \textit{intact}, \textit{pieces}, \textit{mixture} or \textit{soup}. \ourtask poses two vision challenges: \textit{sparse visibility}, as the ingredient may be absent from many frames, and \textit{insufficient visual cues}, as it may become unrecognizable once blended or dissolved.
To study \ourtask, we introduce \ourbenchmark, the first benchmark for this task, re-annotating an existing short-clip segmentation dataset into state-annotated ingredient tracks across 158 full-length videos. We also propose \ourmethod, a baseline for state-aware ingredient segmentation in long videos, with two dedicated components, each addressing a vision challenge. State-aware sampling balances target-present and target-absent frames while covering all ingredient states, while state-guided memory retains reliable regions from earlier states to localize the ingredient under appearance changes. Experiments on \ourbenchmark show that existing methods struggle with \ourtask, while \ourmethod achieves better target-present and state-level segmentation. Nevertheless, its absolute performance highlights that \ourtask remains far from solved.
\end{abstract}   
\maketitle
 
\section{Introduction}
\label{sec:intro}


Tracing ingredients throughout a \textit{long} cooking procedure, \ie, knowing \textit{where each ingredient is and in what state at any moment}, is essential for procedural understanding, food safety, and fine-grained recipe characterization. This requires localizing ingredients with per-frame segments and recognizing their evolving states, even after they become part of a mixture or lose their recognizable appearance. Such traces provide visual evidence of where an ingredient went, \eg, whether it ended up in the dish or was set aside, which step detection~\cite{grauman2024egoexo4d,zanella2026training} alone cannot provide. They also form a fine-grained blueprint of the recipe as executed, recording when each ingredient was added, how it was processed, and for how long, details that are often left implicit in recipes but are crucial to the final dish.

\begin{figure}[t!]
    \centering
    \includegraphics[width=1.0\linewidth]{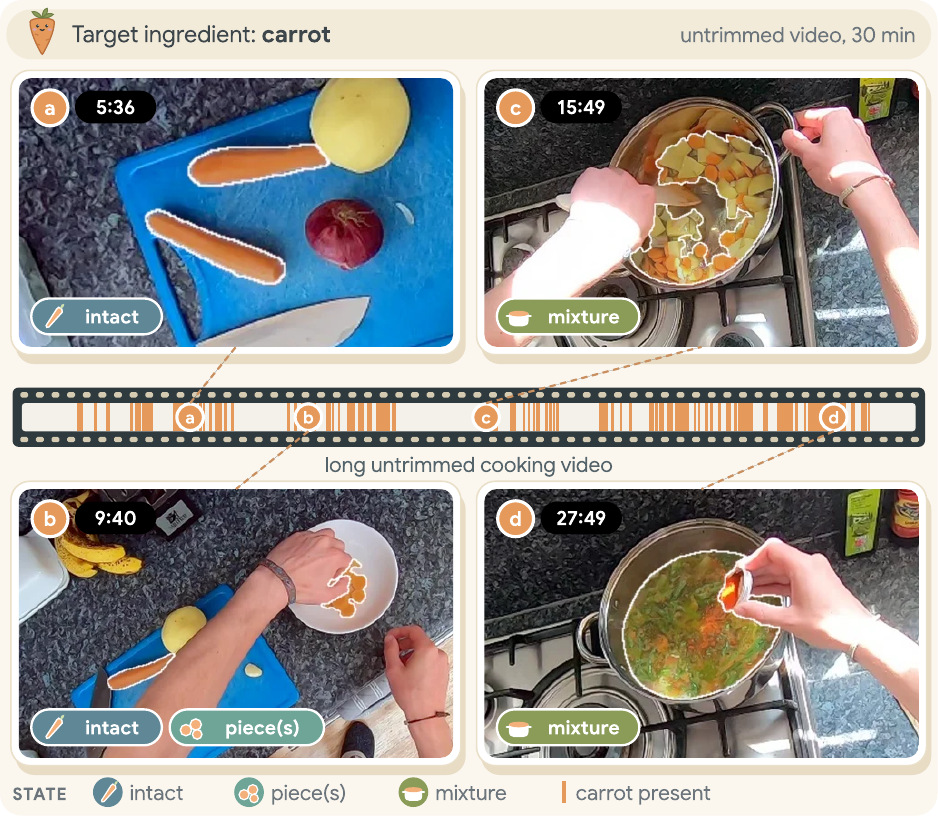}
    \vspace{-15pt}
    \caption{\textbf{Video Object Segmentation and Tracing (\ourtask).} Given a long, untrimmed cooking video and a target ingredient (\eg, \textit{carrot}), \ourtask segments, in every frame, regions where the ingredient is present and recognizes its state, \eg, \textit{intact}, \textit{piece(s)}, or \textit{mixture}. \ourtask presents two vision challenges: \textit{sparse visibility}, as many frames contain no target ingredient, and \textit{insufficient visual cues}, as the ingredient is no longer visually recognizable after several cooking steps, \eg, carrots in a soup.}
    \label{fig:teaser}
\end{figure}

However, segmenting and tracing individual ingredient instances is ill-posed: once a carrot is cut, mixed, or blended, its instance-level identity becomes difficult to maintain. Existing work on tracking ingredient instances through transformations is limited to short clips (about 20s) covering only one or two transformations~\cite{tokmakov2023breaking,sun2026tracking}. VOST~\cite{tokmakov2023breaking}, for instance, propagates a first-frame instance's identity to its resulting parts but marks regions where it mixes with other objects as ``ignore''. In contrast, the ingredient category should remain traceable throughout the cooking procedure. This category-level tracing is also more relevant in practice: following an allergen such as celery, garlic, or nuts reveals whether it ended up in a dish, even after it is no longer visually distinguishable.

In this work, we formalize the task as \textit{Video Object Segmentation and Tracing (\ourtask)}. As shown in \cref{fig:teaser}, given a long, untrimmed cooking video and a target ingredient category (\eg, \textit{carrot}), a model must segment, in every frame, all regions where the ingredient is present and recognize the state of each segmented region, \eg, \textit{intact}, \textit{pieces}, \textit{mixture} or \textit{soup}.
We consider an ingredient present in a region if the entity shown there contains it, \eg, a carrot is present in a soup although it is no longer visually recognizable.
Several states can co-occur in a frame, \eg, some carrots may already be diced while others remain whole on the board.
Moreover, the ingredient is often out of sight, as cooks set it aside while working on other ingredients.

\ourtask thus presents two vision challenges. First, \textit{sparse visibility}: determining when and where an ingredient appears is difficult, as many frames in a long, untrimmed cooking video may contain no target ingredient, providing sparse and imbalanced visual evidence for model learning.
Second, \textit{insufficient visual cues}: even when present, an ingredient may no longer be recognizable from its appearance after a series of cooking steps. Once a carrot is blended into a soup or salt dissolves into a sauce, its presence cannot be inferred from the current frame alone.
Tracing thus requires remembering not only where and when the ingredient appeared, but also how it was processed over time.

To study \ourtask, we introduce \ourbenchmark, featuring long cooking videos with ingredient-level segmentation tracks and state labels. We leverage the closest existing resource, VISOR~\cite{VISOR2022}, which annotates kitchen videos with pixel-level segments and merges pieces of the same class into a single mask. However, VISOR lacks persistent identity: the same ingredient is annotated under different names as its state changes (\eg, \textit{flour} $\rightarrow$ \textit{mixture} $\rightarrow$ \textit{dough}), and its VOS benchmark is restricted to sub-sequences of three actions, fragmenting each trajectory into short, separately evaluated segments. We align VISOR annotations with full video timelines, select ingredient names with GPT assistance and manual review, and re-annotate every mask with the ingredient categories it contains and their state.
Grouping these masks yields one consistent track per ingredient category over the full video.
\ourbenchmark comprises 158 videos with an average length of 11.9 minutes, covering 219 ingredient categories and 639 states.

Experiments on \ourbenchmark show that existing methods struggle with \ourtask. Building on the best existing method~\cite{liang2025referdino}, we further propose \textit{\ourmethod}, a stronger baseline with dedicated components for the challenges of \ourtask.
Specifically, we introduce a state-aware sampling strategy that exposes the model during training to all states of the ingredient and to a controlled share of target-absent frames, addressing sparse visibility.
We also introduce a state-guided memory that keeps a small set of reliable ingredient regions across states and uses them to localize the ingredient after its appearance has changed, addressing insufficient visual cues.
\ourmethod achieves the best target-present segmentation, temporal localization, and state-level segmentation. 
However, its absolute scores show that \ourtask remains far from solved, leaving ample room for future work.

In summary, our main contributions are:
\begin{itemize}
  \item We introduce \textit{\ourtask} to trace a target ingredient through long, untrimmed cooking videos, which is challenging due to sparse visibility and insufficient visual cues.
  \item We present \textit{\ourbenchmark}, the first \ourtask benchmark, with state-annotated ingredient tracks and metrics for segmentation, localization, and states.
  \item We propose \textit{\ourmethod}, a baseline with state-aware sampling to address sparse visibility and a state-guided memory to overcome insufficient visual cues.
  \item We evaluate existing referring video object segmentation methods, showing that \textit{\ourtask remains challenging} and that \textit{\ourmethod is an effective baseline}.
\end{itemize}

\section{Related work}\label{sec:related}

\noindent\textbf{Video object segmentation under transformation.}
Semi-supervised video object segmentation (VOS) propagates a first-frame mask through a video~\cite{pont2017davis,xu2018youtube,yao2020video}.
Memory-based methods~\cite{cheng2022xmem,cheng2024cutie,ravi2025sam,qiao2026learning} match each frame against stored observations of the target, and thus assume that its appearance changes slowly.
This assumption breaks when objects transform.
VOST~\cite{tokmakov2023breaking} collects egocentric clips centered on transformations and shows that state-of-the-art VOS methods degrade sharply on them.
It propagates the identity of a first-frame instance to all its resulting parts, but marks regions where the object mixes with others as ``ignore''.
VSCOS~\cite{yu2023vscos} selects state-changing clips from existing datasets and annotates only the first and last frames of its training videos.
M$^3$-VOS~\cite{chen2025m3vos} extends the scope to phase transitions such as melting and freezing.
Track Any State~\cite{sun2026tracking} recovers the parts that trackers miss after a transformation and describes each state change in a graph of actions and resulting objects, on VOST clips with roughly two transformations per object.
A follow-up work makes this pipeline more efficient~\cite{sun2026efficient}.
A related line localizes state changes instead of tracking objects.
HowToChange~\cite{xue2024learning} temporally localizes the initial, transitioning, and end states of an object, and OSCaR~\cite{nguyen2024oscar} describes state changes in natural language.
These tracking benchmarks follow a target given by a first-frame mask over clips under half a minute.
\ourtask instead traces a text-named ingredient category through minutes-long videos with many transformations and mixtures, assigning a state to every segment.

\begin{figure*}[t]
    \centering
    \includegraphics[width=1.0\linewidth]{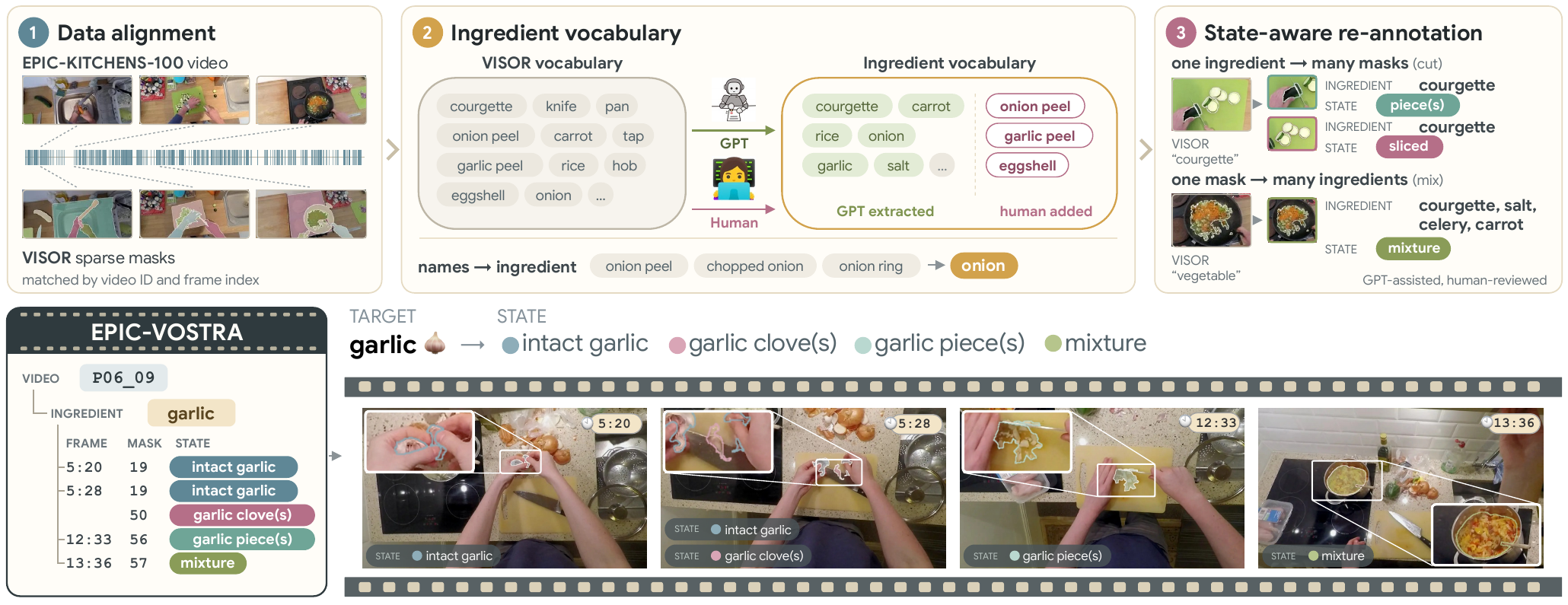}
    \vspace{-15pt}
\caption{
    \textbf{Construction of \ourbenchmark.}
    \textit{Top:} Our three-stage annotation pipeline. \protect\stageicon{1} \textbf{Data alignment} maps sparse VISOR masks to the original EPIC-KITCHENS-100 video timeline.
    \protect\stageicon{2} \textbf{Ingredient vocabulary extraction} identifies ingredient-related labels through GPT-assisted extraction and human verification, and maps different names to canonical ingredient categories.
    \protect\stageicon{3} \textbf{State-aware re-annotation} assigns ingredient identities and states to each mask, handling both one ingredient across multiple masks (cutting) and multiple ingredients within a single mask (mixing).
    All annotations are human-reviewed.
    \textit{Bottom:} An example garlic track illustrates how \ourbenchmark maintains a consistent ingredient identity throughout a long video, spanning intact garlic, cloves, pieces, and mixtures.
}
    \label{fig:dataset_construction}
\end{figure*}

\noindent\textbf{Egocentric video segmentation benchmarks.}
Egocentric videos provide long, unscripted recordings of hand--object interactions.
EPIC-KITCHENS-100~\cite{damen2022rescaling} and Ego4D~\cite{grauman2022ego4d} annotate actions over hundreds of hours of footage, and HD-EPIC~\cite{perrett2025epickichenhd} adds highly detailed annotations of kitchen activities.
VISOR~\cite{VISOR2022} annotates pixel-level masks of hands and active objects at sparse frames of EPIC-KITCHENS-100, together with hand--object relations.
ActionVOS~\cite{ouyang2024actionvos} uses action narrations as prompts to segment the active objects of short clips.
EgoTracks~\cite{tang2023egotracks} targets long-term re-detection in Ego4D videos with box annotations.
EgoMask~\cite{liang2025egomask} derives pixel-level masks from EgoTracks and pairs them with referring expressions, while Long-RVOS~\cite{liang2026longrvos} extends referring segmentation to minute-long videos.
These benchmarks label objects by instance or by semantic class, without states, and none keeps an object's identity once it is mixed with others.
\ourbenchmark reorganizes VISOR into state-annotated ingredient tracks spanning full videos. Detailed differences are given in the \suppmat

\section{\ourtask Task \& Benchmark}
\label{sec:benchmark}
In this section, we first formalize the task, specifying its input and output (\cref{sec:bench:formulation}).
We then describe the construction of \ourbenchmark from EPIC-KITCHENS-100 and VISOR, turning fragmented annotations into state-annotated ingredient segmentation tracks that span the full videos (\cref{sec:bench:dataset}).
Finally, we present the evaluation protocol, including the data split and the evaluation metrics to quantify \ourtask performance (\cref{sec:bench:evalution}).
\subsection{\ourtask Task}
\label{sec:bench:formulation}
\ourtask aims to visually ground and trace a target ingredient (\eg, \textit{carrot}) during a long cooking process. The target ingredient undergoes multiple procedural steps, yielding diverse states (\eg, \textit{intact}, \textit{pieces}, or \textit{mixture}).
Specifically, \ourtask segments all the visual regions where the target ingredient is \textit{present}, and recognizes the state of each part of the ingredient, in every frame. All segments share a single identity, given by the target category, across the whole video.
The ingredient is \textit{present} in a region if the corresponding entity contains it, even though the region may lack the ingredient's typical appearance (\eg, the carrot is \textit{present} in the carrot soup, or the salt is \textit{present} in the dish).
At any moment, each part of the ingredient is in one of a few states, and several states can co-occur in a frame, \eg, \textit{intact} carrots next to diced \textit{pieces}.

Formally, given an untrimmed cooking video $\video=\{\img_t\}_{t=1}^{\numframes}$ and an ingredient category $\ingr\in\ingrset$, \ourtask tasks a model $\model$ to predict the binary mask $\mask_t$ of all pixels where $\ingr$ is present at frame $\img_t$.
Each part of the ingredient can be associated with a state $\stvar\in\stateset$, where $\stateset$ is the set of possible states of ingredients. 
As several states can co-occur in a frame, the ingredient mask $\mask_t$ can be further split into state masks $\mask_t^{\stvar}$ with $\mask_t=\bigcup_{\stvar\in\stateset}\mask_t^{\stvar}$. 
When the ingredient is out of view, $\mask_t=\varnothing$. 
\ourtask aims to develop a model $\model$ to predict $\predmask_t$ whose corresponding ground truth is $\mask_t$ across the video frames:
\begin{equation}
\model(\video,\ingr)=\big\{\predmask_t\big\}_{t=1}^{\numframes},~
\predmask_t=\bigcup_{\stvar\in\stateset}\predmask_t^{\stvar}.
\label{eq:task}
\end{equation}

\noindent\textbf{Challenges.}
\ourtask operates on long, untrimmed cooking videos, in which several ingredients are processed to jointly form a dish.
This raises two main challenges.
\begin{itemize}
    \item \textbf{\textit{Sparse visibility}}: the target ingredient can leave and re-enter the field of view at any time. For example, a carrot may be put away after peeling and brought back several minutes later. Many frames therefore contain no target at all. A model must avoid false detections in these frames and recover the ingredient when it returns.
\item \textbf{\textit{Insufficient visual cues}}: state changes come from transformations such as cutting, mixing, and blending, which progressively erase the visual identity of the ingredient. For example, a carrot is diced and later blended into a soup, and salt dissolves into a sauce. The ingredient is then present but no longer visible as itself, so the current frame alone cannot reveal it. A model must instead reason over time about how the ingredient was processed.
\end{itemize}

\subsection{\ourbenchmark dataset construction}
\label{sec:bench:dataset}
We construct \ourbenchmark upon EPIC-KITCHENS-100~\cite{damen2022rescaling} and its VISOR~\cite{VISOR2022} annotations.
VISOR provides segmentation annotations on hands and active objects (\eg, utensils, containers, and ingredients) for short sub-sequences of three consecutive actions. 
Each mask is named after the ingredient's current form,
\eg, \texttt{mushroom} before cutting and \texttt{mushroom piece} afterward.
Mixing mushrooms with carrots changes the mask label to \texttt{mixture}, obscuring ingredient identities.
We retain the original VISOR masks and re-annotate only their ingredient identities and states (Fig.~\ref{fig:dataset_construction}, top), with details in the \suppmat.

\noindent\textbf{Data alignment.}
As VISOR's sub-sequences scatter one ingredient's masks across many clips, we map them back onto the original EPIC-KITCHENS-100 frames (stage~\stageicon{1}), using video identifiers and VISOR's frame correspondences, and keep the original mask IDs and metadata.
Instead of treating sub-sequences as independent clips, we preserve the original video timeline.
Annotations from different stages of a recipe thus fall into one continuous video, including intervals where an ingredient disappears and returns transformed.
Mask overlays confirm the alignment.

\noindent\textbf{Ingredient vocabulary extraction.}
VISOR names the same ingredient differently across clips, \eg, \texttt{garlic} or \texttt{garlic clove}.
Moreover, tracing an ingredient over a long video means following it into mixtures and dishes, so the vocabulary must also include names such as \texttt{mixture}, \texttt{dough}, \texttt{soup}, or \texttt{pizza}, whose masks contain ingredients.
To collect all ingredient-related masks, we prompt GPT to extract such names from the full VISOR vocabulary (stage~\stageicon{2}) and manually add the names it overlooks, such as \texttt{onion peel} or \texttt{carrot end}.

\noindent\textbf{State-aware mask re-annotation.}
To link masks across transformations, each retained mask must record which ingredients it shows and in what state.
We assign ingredient categories and states to each mask using its VISOR label and surrounding video history (stage~\stageicon{3}), following two principles: \textit{one-to-many transformations} where cutting yields several masks of one ingredient, and \textit{many-to-one transformations} where one mask belongs to several ingredients.
First, a whole or cut ingredient belongs to one category, \eg, the mask of \texttt{courgette} is \textit{courgette} in state \textit{intact}, and the mask of \texttt{courgette pieces} is \textit{courgette} in state \textit{pieces}.
Second, a mixture belongs to all ingredients it contains, \eg, mask of \texttt{vegetable} belongs to \textit{carrot}, \textit{courgette}, \textit{celery}, and \textit{salt}. Annotators examine both local and global video context to trace ingredients into mixtures and consistently label their masks across the video. 
For example, after carrot pieces are added to soup, subsequent VISOR soup masks are associated with \textit{carrot} with state as \textit{mixture}.
In total, \ourbenchmark contains 219 ingredients and 639
\texttt{(ingredient, state)} pairs, mapped to 88 shared states
(\eg, \textit{intact carrot} and \textit{intact cucumber} share
\textit{intact}), covering all 28 unseen ingredients.
See the \suppmat for more details.

\noindent\textbf{Long-term ingredient track.}
For each video and ingredient category, we collect at every annotated frame all masks containing the ingredient, grouped by state, which yields the targets of \cref{sec:bench:formulation}.
The track keeps one identity across cutting and mixing, since a mixture mask joins the track of each ingredient it contains. 
Annotators review every track, fixing labels and mixture memberships.
Fig.~\ref{fig:dataset_construction} (bottom) shows a garlic track that spans intact garlic, cloves, pieces, and mixtures under the same category.

\begin{figure*}[t]
    \centering
    \includegraphics[width=1.0\linewidth]{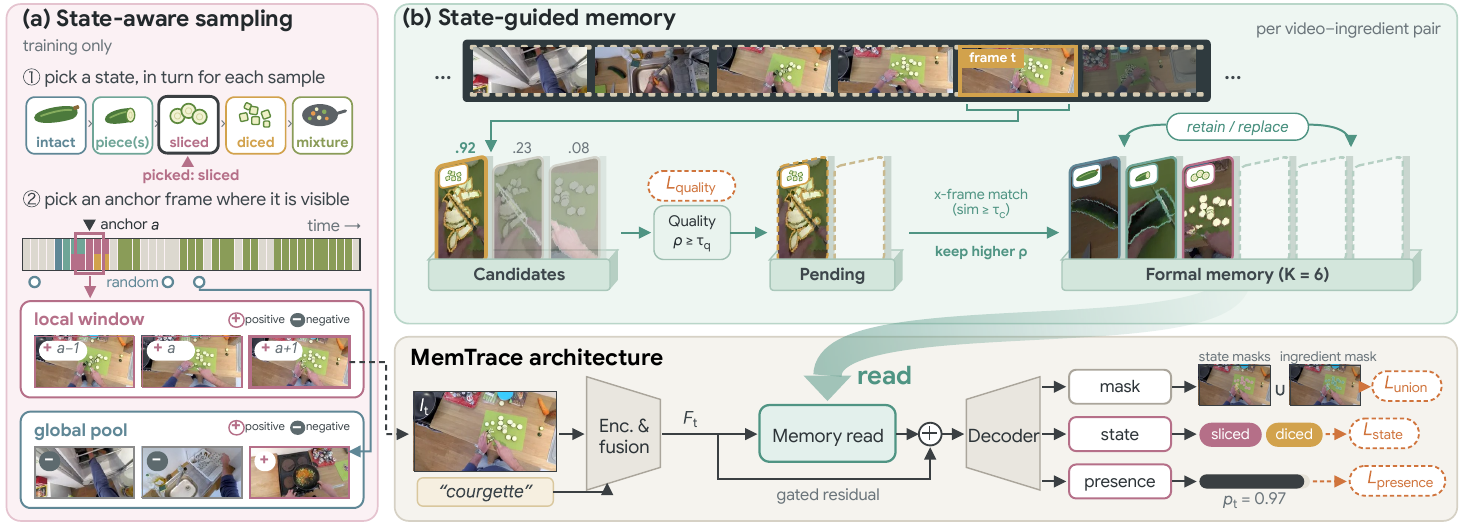}
    \vspace{-15pt}
\caption{\textbf{Overview of \ourmethod.}
For each frame, \ourmethod combines current-frame features with retrieved memory to predict state-wise masks, ingredient states, and target presence.
\textbf{(a) State-aware sampling} (training only) rotates anchors across ingredient states and samples positive and negative frames from local and global pools.
\textbf{(b) State-guided memory} filters candidates by quality, holds promising regions in a pending set, and promotes confirmed regions across frames to a bounded formal memory for later retrieval.}

    \label{fig:method}
\end{figure*}

\subsection{Evaluation protocol}
\label{sec:bench:evalution}

\noindent\textbf{Data split.} We adopt the official VISOR train/val split~\cite{VISOR2022}, with 115 training and 43 validation videos, as test annotations are withheld by the challenge server. 
The split evaluates generalization along two axes: \textit{unseen kitchens} and \textit{unseen ingredients}. Specifically, 5 of the 24 validation kitchens are absent from training, testing robustness to unfamiliar layouts, utensils, lighting, and cooking habits. Additionally, 28 ingredient categories appear only in validation, testing whether models can trace ingredients specified by name despite never seeing them processed. For the remaining kitchens, videos are split so that roughly 80\% of their masks belong to training. 
We report results on the full validation set (\emph{Overall}) and its \emph{Unseen} (validation-only ingredient categories) and \emph{Seen} (remaining categories) subsets.

\noindent\textbf{Metrics.}
Although models process the full video, predictions are scored only on the sparse frames $\annframes$ annotated in VISOR.
We measure performance in terms of \textbf{\textit{spatial accuracy}}, \textbf{\textit{temporal accuracy}}, and \textbf{\textit{spatiotemporal accuracy}}.

For \textbf{\textit{spatial accuracy}}, we report $\mathcal J\&\mathcal F$, the frame average of region IoU $\mathcal J_t$ and boundary F-measure $\mathcal F_t$,
\begin{equation}
\mathcal{J}_t =
\frac{|\predmask_t\cap\mask_t|}
     {|\predmask_t\cup\mask_t|},
\qquad
\mathcal{F}_t =
\frac{2P_t^{b}R_t^{b}}{P_t^{b}+R_t^{b}},
\label{eq:frame-metrics}
\end{equation}
where $P_t^{b}$ and $R_t^{b}$ are boundary precision and recall, and $\mathcal J_t=\mathcal F_t=1$ when both masks are empty.

However, in long videos, target-absent frames can dominate $\mathcal J\&\mathcal F$, yielding high scores without segmenting the ingredient.
We therefore introduce $\mathcal J\&\mathcal F_e$ as our primary spatial metric, averaging only over target-present frames to measure ingredient segmentation quality.
We report $\mathcal J\&\mathcal F_e$ at the ingredient level and $\mathcal J\&\mathcal F_e^S$ at the state level, retaining $\mathcal J\&\mathcal F$ for completeness.
Temporal and spatiotemporal metrics account for false positives on target-absent frames.

For \textbf{\textit{temporal accuracy}}, we report tIoU~\cite{liang2026longrvos} computed as $\frac{|T^G\cap T^P|}{|T^G\cup T^P|}$, where $T^G=\{t\in\annframes:\mask_t\neq\varnothing\}$ is the ground-truth presence set and $T^P=\{t\in\annframes:\predmask_t\neq\varnothing\}$ is the predicted one. Finally, for \textbf{\textit{spatiotemporal accuracy}}, we report $\mathcal J\&\mathcal F_v$~\cite{hong2026favos} and vIoU~\cite{liang2026longrvos}. $\mathcal J\&\mathcal F_v$ computes $\mathcal J$ and $\mathcal F$ on mask volumes stacked over time, removing per-frame rewards for jointly empty masks but still penalizing false positives, and vIoU is computed as $\frac{1}{|T^G\cup T^P|}\sum_{t\in T^G\cap T^P}\mathcal{J}_t$.


\section{Method}\label{sec:method}
As shown in \cref{fig:method}, \ourmethod combines current-frame features with memory to predict state-wise
masks, ingredient states, and presence. Specifically, we introduce \emph{state-aware sampling} for sparse visibility (\cref{sec:method:sampling}) and \emph{state-guided memory} for insufficient visual cues (\cref{sec:method:memory}).

\subsection{State-aware sampling}
\label{sec:method:sampling}

Training on full-length videos is expensive, while uniform sampling overrepresents target-absent frames and frequent ingredient states.
We propose \textit{state-aware sampling} (\cref{fig:method}(a)) to improve state coverage and balance target presence within a fixed frame budget.

\noindent\textbf{State-rotating anchors.}
Uniform frame sampling favors frequent states, leaving rare or short-lived states underrepresented.
We instead rotate through the observed states of each ingredient, selecting one state per training sample.
For the selected state $\stvar$, an anchor frame $\anchorframe$ is sampled uniformly from annotated frames where that state is visible:
\begin{equation}
\posframes^{\stvar}
= \{t\in\annframes:\mask_t^{\stvar}\neq\varnothing\},
\qquad
\anchorframe \sim \uniform(\posframes^{\stvar}).
\label{eq:sampling}
\end{equation}

\noindent\textbf{Local-to-global sampling.}
We form a local window
$\{\anchorframe-1,\anchorframe,\anchorframe+1\}$
to preserve temporal continuity and a global pool of remaining frames for diverse states and contexts.
We sample positive and negative frames at a 4:2 ratio.
Positive frames contain the ingredient in any state, while negative frames are annotated as target-absent.
We sample from the local window first, fill the remaining slots from the global pool, and order the selected frames by time.
State-aware sampling is used only during training.

\subsection{State-guided memory}
\label{sec:method:memory}

Historical observations help localize ingredients after appearance changes.
However, multiple states may coexist, and recent predictions may be occluded or inaccurate.
We propose \textit{state-guided memory} to retain reliable ingredient regions across different states for subsequent frames.

\noindent\textbf{Memory structure.}
For each video--ingredient pair, we maintain a \emph{pending set} and a \emph{formal memory} with at most $\numslots$ slots (\cref{fig:method}(b)).
The pending set holds promising regions awaiting cross-frame confirmation, preventing unreliable single-frame predictions from entering long-term memory.
The formal memory stores confirmed regions for subsequent retrieval.

\noindent\textbf{Memory update.}
Without ground truth at inference, we use a lightweight quality estimator to assess predicted regions.
For each candidate $i$, it takes the mask-query embedding, the region feature $\regfeat_i$ pooled from pre-fusion features, the target text embedding, and box, score, and mask statistics, all with stop-gradient.
It predicts a quality score $\qual_i\in[0,1]$, supervised by the maximum IoU over ground-truth state masks:
\begin{equation}
\qual_i^{*} =
\begin{cases}
\displaystyle
\max_{\stvar\in\activestates_t}
\iou\big(
\candmask_i,\mask_t^{\stvar}
\big),
& \activestates_t\neq\varnothing,\\
0, & \activestates_t=\varnothing.
\end{cases}
\label{eq:iou_supervise}
\end{equation}
where $\candmask_i$ denotes the predicted region of candidate \(i\). This rewards candidates that correctly cover any ingredient state.
At inference, only predicted quality scores are used.

A nonduplicate candidate exceeding the quality threshold enters the pending set.
It is promoted to the formal memory when a high-quality observation from another frame matches its appearance above a similarity threshold, and the higher-quality observation is retained.
To reduce redundancy in the formal memory, we measure similarity using appearance and predicted state distributions:
\begin{equation}
\simscore_{ij} =
(1-\simweight)
\frac{1+\cos(\regfeat_i,\regfeat_j)}{2}
+
\simweight\cos(\statedist_i,\statedist_j),
\label{eq:history_similarity}
\end{equation}
where $\statedist_i$ is the predicted state distribution and $\simweight$ balances the terms.
When the formal memory is full, we combine its records with the new candidate into $\candset_t$ and select the $\numslots$ records that maximize quality-weighted coverage:
\begin{equation}
\memset_t =
\argmax_{\substack{
\memset\subseteq\candset_t\\
|\memset|=\numslots}}
\sum_{i\in\candset_t}
\qual_i
\max_{j\in\memset}
\left(\qual_j \simscore_{ij}\right).
\label{eq:history_selection}
\end{equation}
where $\memset$ is a candidate subset.
By incorporating predicted state distributions, the selection
favors reliable memory regions covering diverse ingredient states.

\noindent\textbf{Memory reading.}
The model retrieves historical regions from the formal memory, weighting their contributions by quality and source-frame presence.
For a current-frame token $\curfeat$ and a memory token $\memtok_j$, the attention logit is
\begin{equation}
\logit_j
=
\frac{
(\Wq\bar{\curfeat})^\top
(\Wk\bar{\memtok}_j)
}{\sqrt{\featdim}}
+\log\reliab_j,
\label{eq:history_reading}
\end{equation}
where bars denote normalization and
$\reliab_j=\max(\qual_j\,\presscore_{t_j},\reliabeps)$
combines region quality with the presence score of its source frame.
The softmax-normalized logits weight the memory values to produce the retrieved feature $\retfeat$.
A learnable null key with zero value handles empty or irrelevant memory.
We fuse the retrieved feature through a bounded gated residual:
$\widetilde{\curfeat}=\curfeat+\gate(\curfeat,\retfeat)$.
Memory tokens carry no fixed state labels, allowing earlier states to support localization after appearance changes.
Stored records are detached and used only for subsequent frames.

\begin{table*}[t!]
\centering
\caption{\textbf{Comparison on \ourbenchmark.} We report \inlineColorbox{spatial}{\emph{spatial}}, \inlineColorbox{temporal}{\emph{temporal}}, and \inlineColorbox{spatiotemporal}{\emph{spatiotemporal}} metrics on the full validation set (\emph{Overall}) and \emph{Seen}/\emph{Unseen} subsets. Temporal and spatiotemporal metrics evaluate ingredient localization over the full timeline. The spatial metrics also report $\mathcal{J}\&\mathcal{F}_e^S$ to measure segmentation when the corresponding state is present. \inlineColorbox{lightgray}{$\mathcal{J}\&\mathcal{F}$} can be inflated by predicting mainly empty masks and we report \textit{Empty prediction} for reference. Best and second-best results are \textbf{bold} and \underline{underlined}, respectively.}
\label{tab:comparison}
\vspace{-5pt}
\resizebox{\textwidth}{!}{%
\begin{tabular}{lcccccc|cccccc|cccccc}
\toprule
\multirow{2}{*}{\textbf{Method}} &
\multicolumn{6}{c|}{\textbf{Overall}} &
\multicolumn{6}{c|}{\textbf{Seen}} &
\multicolumn{6}{c}{\textbf{Unseen}} \\

\cmidrule(lr){2-7} \cmidrule(lr){8-13} \cmidrule(lr){14-19}
& \cellcolor{spatial}{$\mathcal{J}\&\mathcal{F}$} & \cellcolor{spatial}{$\mathcal{J}\&\mathcal{F}_e$} & \cellcolor{spatial}{$\mathcal{J}\&\mathcal{F}_e^S$}  & \cellcolor{temporal}{tIoU} & \cellcolor{spatiotemporal}{vIoU} & \cellcolor{spatiotemporal}{$\mathcal{J}\&\mathcal{F}_v$}
& \cellcolor{spatial}{$\mathcal{J}\&\mathcal{F}$} & \cellcolor{spatial}{$\mathcal{J}\&\mathcal{F}_e$} & \cellcolor{spatial}{$\mathcal{J}\&\mathcal{F}_e^S$}  & \cellcolor{temporal}{tIoU} & \cellcolor{spatiotemporal}{vIoU} & \cellcolor{spatiotemporal}{$\mathcal{J}\&\mathcal{F}_v$}
& \cellcolor{spatial}{$\mathcal{J}\&\mathcal{F}$} & \cellcolor{spatial}{$\mathcal{J}\&\mathcal{F}_e$} & \cellcolor{spatial}{$\mathcal{J}\&\mathcal{F}_e^S$}  & \cellcolor{temporal}{tIoU} & \cellcolor{spatiotemporal}{vIoU} & \cellcolor{spatiotemporal}{$\mathcal{J}\&\mathcal{F}_v$}\\
\midrule
\emph{Empty prediction}
& \cellcolor{lightgray}\emph{82.65} & \emph{0.0} & \emph{0.0} & \emph{0.0} & \emph{0.0} & \emph{0.0} 
& \cellcolor{lightgray}\emph{82.28} & \emph{0.0} & \emph{0.0} & \emph{0.0} & \emph{0.0} & \emph{0.0} 
& \cellcolor{lightgray}\emph{85.39} & \emph{0.0} & \emph{0.0} & \emph{0.0} & \emph{0.0} & \emph{0.0} \\
\midrule
ReferFormer {\tiny [CVPR'22]} 
& \cellcolor{lightgray}39.06 & 37.57 & 16.46  & 22.03 & 10.24 & 19.78 
& \cellcolor{lightgray}38.97 & 37.36 & 16.05  & 22.33 & 10.42 & 20.14
& \cellcolor{lightgray}39.74 & 39.16 & \underline{19.69}  & 19.85 &  8.91 & 17.12\\
ReferDINO {\tiny [ICCV'25]}   
& \cellcolor{lightgray}56.66 & \underline{40.50} & \underline{20.25}  & \underline{25.12} & \underline{14.44} & \underline{21.95}  
& \cellcolor{lightgray}56.59 & \underline{40.61} & \underline{20.52}  & \underline{25.24} & \underline{14.73} & \textbf{22.49}
& \cellcolor{lightgray}57.19 & \underline{39.63} & 18.03  & \underline{24.25} & 12.31 & 17.98 \\
SAMWISE {\tiny [CVPR'25]}     
& \cellcolor{lightgray}63.42 & 25.31 & 11.30  & 21.69 & 10.52 & 19.76  
& \cellcolor{lightgray}63.45 & 25.54 & 11.20  & 21.77 & 10.71 & 20.26 
& \cellcolor{lightgray}63.22 & 23.65 & 12.08  & 21.10 &  9.08 & 16.02\\
GLUS {\tiny [CVPR'25]}        
& \cellcolor{lightgray}\textbf{73.77} & 17.82 & 12.74  & 20.96 & 8.59  & 8.42 
& \cellcolor{lightgray}\textbf{74.06} & 17.13 & 12.82  & 21.22 & 8.52  & 7.87 
& \cellcolor{lightgray}\underline{71.65} & 22.87 & 12.15  & 19.01 & 9.11  & 12.78 \\
ReferMo {\tiny [CVPR'26]}     
& \cellcolor{lightgray}67.35 & 28.76 & 20.14  & 24.12 & 13.51 & 14.70 
& \cellcolor{lightgray}67.43 & 28.90 & 20.47  & 24.17 & 13.69 & 14.52  
& \cellcolor{lightgray}66.79 & 27.75 & 17.71  & 23.71 & 12.17 & 16.13  \\
SAM3 {\tiny [ICLR'26]} & \cellcolor{lightgray}\underline{72.74} & 31.11 & 16.67 & 24.69 & 14.37 & 20.09 &  \cellcolor{lightgray}\underline{72.17} & 31.07 & 16.77 & 24.91 & 14.20 & 19.95 &  \cellcolor{lightgray}\textbf{76.92} & 31.38 & 15.91 & 23.04 & \textbf{15.62} & \textbf{21.17} \\
\textbf{\ourmethod (Ours)   }                       
& \cellcolor{lightgray}58.80 & \textbf{41.40} & \textbf{22.60}  & \textbf{27.27} & \textbf{14.87} & \textbf{22.01}
& \cellcolor{lightgray}58.91 & \textbf{41.55} & \textbf{22.44}  & \textbf{27.38} & \textbf{15.11} & \underline{22.42}
& \cellcolor{lightgray}57.99 & \textbf{40.26} & \textbf{23.82}  & \textbf{26.49} & \underline{13.10} & \underline{18.95} \\
\bottomrule
\end{tabular}%
}
\end{table*}

\subsection{Training objectives}
\label{sec:loss}

In addition to the ReferDINO losses $\loss_0$, we introduce a state classification loss and three auxiliary losses.

\noindent\textbf{Target-union loss.}
An ingredient may occupy multiple regions and states within a frame.
We merge predicted masks within each state and then across states:
\begin{equation}
\predmask_t^{\stvar}=\bigcup_{\hat m\in\predset_t^{\stvar}}\hat m,
\qquad
\predmask_t=\bigcup_{\stvar\in\stateset}\predmask_t^{\stvar},
\label{eq:union}
\end{equation}
where $\predset_t^{\stvar}$ contains masks assigned to state $\stvar$, and $\bigcup$ denotes a differentiable soft union.
We supervise the merged mask using
\begin{equation}
\loss_{\mask} =
\operatorname{Focal}(\predmask_t,\mask_t)
+
\operatorname{Dice}(\predmask_t,\mask_t).
\label{eq:union_loss}
\end{equation}

\noindent\textbf{Memory-quality loss.}
We train the quality estimator with a balanced squared error $\loss_{\qual}$ using targets from \cref{eq:iou_supervise}.
Candidates with positive and zero overlap are averaged separately to avoid background dominance.
Detached inputs restrict updates to the quality head.

\noindent\textbf{Presence loss.}
We supervise the presence branch with binary cross-entropy:
\begin{equation}
\loss_{\presscore} =
\sum_{t\in\presframes}\operatorname{BCE}(\presscore_t,1)
+
\negweight\sum_{t\in\absframes}\operatorname{BCE}(\presscore_t,0),
\label{eq:presence_loss}
\end{equation}
where $\presframes$ and $\absframes$ denote the sampled target-present and target-absent frames.
The weight $\negweight<1$ down-weights negatives, and the loss is averaged over all sampled frames.

\noindent\textbf{Overall objective.}
The total loss is
\begin{equation}
\loss =
\loss_0
+\loss_{\stvar}
+\loss_{\mask}
+\qualweight\,\loss_{\qual}
+\loss_{\presscore},
\label{eq:total_loss}
\end{equation}
where $\loss_{\stvar}$ is the state cross-entropy and $\qualweight$ weights $\loss_{\qual}$.

\section{Experiments}
\label{sec:exp}

We evaluate \ourmethod and existing referring video object segmentation (RVOS) methods on \ourbenchmark, following the data split and evaluation metrics of \cref{sec:bench:evalution}.
We first compare all methods on the full validation set (\emph{Overall}) and on its \emph{Seen} and \emph{Unseen} subsets (\cref{sec:exp:main}), and then ablate the components and design choices of \ourmethod (\cref{sec:exp:ablation}).

\noindent\textbf{Baselines.} 
We compare six representative RVOS methods.
ReferFormer~\cite{wu2022language} uses text-conditioned queries to generate dynamic mask kernels, while
ReferDINO~\cite{liang2025referdino} extends GroundingDINO~\cite{liu2024grounding} with mask decoding and cross-modal temporal modeling.
SAMWISE~\cite{cuttano2025samwise} injects language and temporal cues into SAM2~\cite{ravi2025sam} through lightweight adapters, and
GLUS~\cite{lin2025glus} unifies global and local reasoning within a single multimodal large language model.
ReferMo~\cite{liang2026longrvos} combines motion cues with local-to-global modeling to capture long-term dependencies.
SAM3~\cite{carion2026sam} combines concept-conditioned detection with memory-based tracking for promptable segmentation.
All methods are trained only on the training split of \ourbenchmark, without additional segmentation data.
To adapt them to \ourtask, we add the same state classification head as \ourmethod and take the union of their state-specific masks as the ingredient mask.
Our ablation baseline incorporates the target-union loss in \cref{eq:union_loss}.

\noindent\textbf{Implementation details.} Our model builds on pretrained GroundingDINO~\cite{liu2024grounding},
with Swin Transformer and BERT as the visual and text backbones, respectively.
We freeze most pretrained parameters and fine-tune rank-32 LoRA adapters in the Transformer encoder and decoder. New modules are trained from scratch. 
The 10-epoch training run takes approximately 3 hours on 2 NVIDIA A100 GPUs. We use AdamW with a global batch size of 4 clips, an initial learning rate of $2\times10^{-4}$, and a weight decay of $10^{-4}$.
Each training clip contains 6 frames, comprising 4 ingredient-present and 2 ingredient-absent frames whenever feasible.
Training anchors are constructed with \texttt{sampling\_step}=256.
At inference, we process all frames of each validation video chronologically and retain queries with object probability $\geq 0.20$, taking 50 minutes in total on two NVIDIA A100 GPUs.
For state-guided memory, the formal memory has $\numslots=6$ slots, the quality and appearance similarity thresholds for memory updates are 0.5 and 0.8, $\simweight=0.25$ in \cref{eq:history_similarity}, and $\reliabeps=10^{-4}$ in \cref{eq:history_reading}.
For the losses, we set $\negweight=0.75$ in \cref{eq:presence_loss} and $\qualweight=0.25$ in \cref{eq:total_loss}.
The state classification head predicts 88 state categories shared across ingredients.
Details are given in the \suppmat

\begin{figure*}[t]
    \centering
    \includegraphics[width=1.0\linewidth]{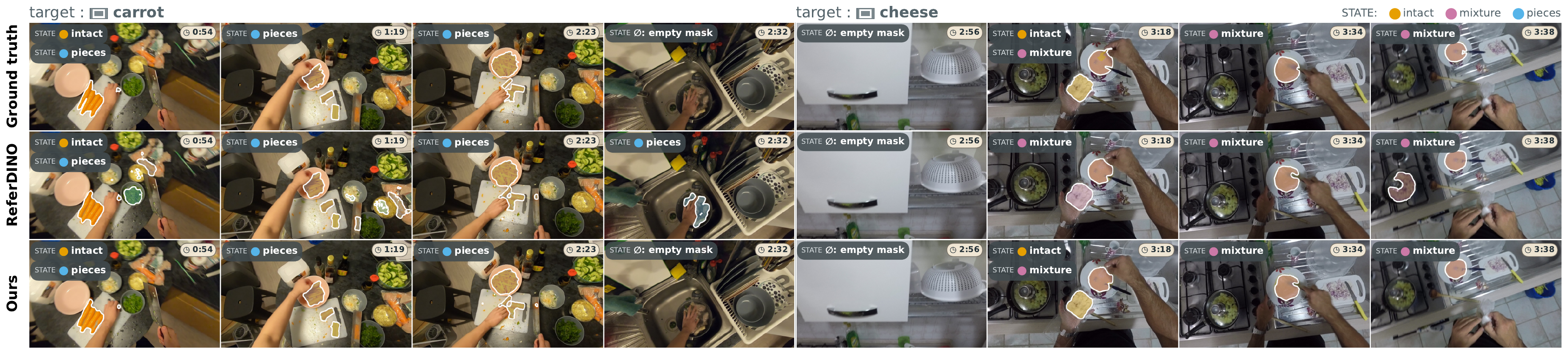}
    \vspace{-15pt}
    \caption{
    \textbf{Qualitative comparison between \ourmethod and ReferDINO.} White outlines indicate where the target ingredient is present, and mask colors denote their states. Compared with ReferDINO, \ourmethod reduces false detections, segments \textit{pieces} better, and correctly predicts absence for carrot, and for cheese better recognizes co-occurring \textit{intact} and \textit{mixture} states and segments the \textit{mixture} in later frames.}
    \label{fig:qualitative}
\end{figure*}
\subsection{Main comparison}
\label{sec:exp:main}
\noindent\textbf{Results on \textit{Overall}.}
We present the performance comparison on \ourbenchmark in Table~\ref{tab:comparison} , reporting results for ingredient segmentation and state recognition across multiple metrics on the full validation set (\emph{Overall}). 
We include an \emph{Empty prediction} baseline that outputs empty masks for all frames. Despite never segmenting an ingredient, it achieves $\mathcal{J}\&\mathcal{F}$ of 82.65, while scoring 0 on all other metrics. This illustrates how rewards for correct absence predictions can yield high frame-averaged scores under \emph{sparse visibility}, even without meaningful ingredient segmentation. 
SAMWISE, GLUS, and ReferMo achieve higher $\mathcal{J}\&\mathcal{F}$ than ReferDINO but lower ingredient $\mathcal{J}\&\mathcal{F}_e$ and state $\mathcal{J}\&\mathcal{F}_e^S$. \ourmethod improves $\mathcal{J}\&\mathcal{F}$ over ReferDINO while achieving the highest ingredient $\mathcal{J}\&\mathcal{F}_e$, $\mathcal{J}\&\mathcal{F}_v$, and vIoU, suggesting a more favorable balance between handling ingredient absence and segmenting ingredients when present. It also achieves the best tIoU and state $\mathcal{J}\&\mathcal{F}_e^S$, gaining 2.15 and 2.35 over ReferDINO, respectively, indicating improvements in both temporal ingredient localization and state recognition.
Fig.~\ref{fig:qualitative} compares \ourmethod and ReferDINO in ingredient localization and state recognition. For \emph{carrot}, \ourmethod reduces false detections and improves \emph{pieces} segmentation while correctly predicting absence. For \emph{cheese}, it better recognizes co-occurring \emph{intact} and \emph{mixture} states and segments the mixture in later frames. More qualitative results are provided in the \suppmat

\noindent\textbf{Results on \textit{Seen} and \textit{Unseen}.} 
We further evaluate generalization on the \emph{Seen} and \emph{Unseen} subsets in Table~\ref{tab:comparison}. 
\ourmethod achieves the highest ingredient-level $\mathcal{J}\&\mathcal{F}_e$, state-level $\mathcal{J}\&\mathcal{F}_e^S$, and tIoU on both \emph{Seen} and \emph{Unseen}.
It also achieves the highest vIoU on \emph{Seen} and ranks second in vIoU and $\mathcal{J}\&\mathcal{F}_v$ on \emph{Unseen}.



\subsection{Ablation studies}
\label{sec:exp:ablation}
\noindent\textbf{Component ablation.}
In Table~\ref{tab:ablation_modules}, State-Aware Sampling (SAS) alone achieves the highest $\mathcal{J}\&\mathcal{F}_e$ and state $\mathcal{J}\&\mathcal{F}_e^S$, but lower $\mathcal{J}\&\mathcal{F}$, tIoU, and vIoU than the baseline, suggesting that stronger ingredient-present supervision encourages non-empty predictions at the expense of temporal localization. State-Guided Memory (SGM) alone yields the best $\mathcal{J}\&\mathcal{F}$ and $\mathcal{J}\&\mathcal{F}_v$ but reduces both $\mathcal{J}\&\mathcal{F}_e$ scores. Frequent ingredient-absent frames under random sampling may bias
memory learning toward absence, favoring empty predictions.
Combining SAS and SGM improves both $\mathcal{J}\&\mathcal{F}_e$
scores over SGM alone and achieves the highest tIoU and vIoU.
Compared with SAS alone, the lower $\mathcal{J}\&\mathcal{F}_e$
mainly results from reduced positive-frame recall, despite
higher conditional segmentation scores on detected frames.
The joint model improves all six metrics over the baseline,
gaining 2.34 in tIoU and 3.91 in state
$\mathcal{J}\&\mathcal{F}_e^S$.
These results suggest that SAS mitigates absence bias in
memory learning, while SGM complements SAS in temporal localization.

\begin{table}[t]
\centering
\caption{
\textbf{Component Ablation.} The first row is our baseline without SAS or SGM.
We evaluate SAS and SGM on \emph{Overall} using \inlineColorbox{spatial}{\emph{spatial}}, \inlineColorbox{temporal}{\emph{temporal}}, and \inlineColorbox{spatiotemporal}{\emph{spatiotemporal}} metrics.
Best results are in \textbf{bold}, and second best are \underline{underlined}.
}
\vspace{-8pt}
\label{tab:ablation_modules}
\resizebox{\linewidth}{!}{
\begin{tabular}{cccccccc}
\toprule
SAS & SGM & \cellcolor{spatial}{$\mathcal{J}\&\mathcal{F}$} & \cellcolor{spatial}{$\mathcal{J}\&\mathcal{F}_e$} & \cellcolor{spatial}{$\mathcal{J}\&\mathcal{F}_e^S$}  & \cellcolor{temporal}{tIoU} & \cellcolor{spatiotemporal}{vIoU} & \cellcolor{spatiotemporal}{$\mathcal{J}\&\mathcal{F}_v$} \\
\midrule
\nmark & \nmark     &  \cellcolor{lightgray}56.95 & 39.14 & 18.69  & \underline{24.93} & 14.46 & 21.96\\
\ymark & \nmark     &  \cellcolor{lightgray}33.67 & \textbf{48.11} & \textbf{26.97} & 21.21 & 11.01 & 17.54 \\
\nmark & \ymark     &  \cellcolor{lightgray}\textbf{69.94} & 30.62 & 13.96 & 23.85  & \underline{14.72} & \textbf{22.51}   \\
\ymark & \ymark  &   \cellcolor{lightgray}\underline{58.80} & \underline{41.40} & \underline{22.60}  & \textbf{27.27} & \textbf{14.87} & \underline{22.01}\\
\bottomrule
\end{tabular}
}
\end{table}

\noindent\textbf{Sampling strategy.}
We compare random sampling~\cite{liang2025referdino} with fixed and proportional sampling, using 6 frames per clip (Table~\ref{tab:ablation_sampling}).
Proportional achieves the highest $\mathcal{J}\&\mathcal{F}$, nearly matching the Empty prediction baseline, but performs worst on all remaining metrics, since matching each ingredient's presence frequency gives too little supervision on ingredient-present frames. With fixed sampling, increasing the number of ingredient-present frames from 3 to 5 improves ingredient $\mathcal{J}\&\mathcal{F}_e$ and state $\mathcal{J}\&\mathcal{F}_e^S$ while reducing $\mathcal{J}\&\mathcal{F}$.
We therefore use 4 ingredient-present and 2 ingredient-absent frames per clip by default.

\begin{table}[t]
\centering
\caption{\textbf{Sampling strategy.} Each training clip contains 6 frames. Original denotes random sampling~\cite{liang2025referdino}. Fixed $k/6$ uses $k$ ingredient-present and 6-$k$ ingredient-absent frames. Proportional sets $k=\max\{1,\lfloor 6r_{v,c}+0.5\rfloor\}$, where $r_{v,c}$ is the fraction of frames in training video $v$ with a nonempty gt mask for ingredient.
We report \inlineColorbox{spatial}{\emph{spatial}}, \inlineColorbox{temporal}{\emph{temporal}}, and \inlineColorbox{spatiotemporal}{\emph{spatiotemporal}} metrics on \emph{Overall}. 
Best results are in \textbf{bold}, and second best are \underline{underlined}.
}
\vspace{-8pt}
\label{tab:ablation_sampling}
\resizebox{\linewidth}{!}{
\begin{tabular}{lcccccc}
\toprule
Strategy
& \cellcolor{spatial}{$\mathcal{J}\&\mathcal{F}$} & \cellcolor{spatial}{$\mathcal{J}\&\mathcal{F}_e$} & \cellcolor{spatial}{$\mathcal{J}\&\mathcal{F}_e^S$}  & \cellcolor{temporal}{tIoU} & \cellcolor{spatiotemporal}{vIoU} & \cellcolor{spatiotemporal}{$\mathcal{J}\&\mathcal{F}_v$} \\
\midrule
\emph{Empty prediction} & \cellcolor{lightgray}\emph{82.65} & \emph{0.0} & \emph{0.0} & \emph{0.0} & \emph{0.0} & \emph{0.0} \\
\midrule
Original    &  \cellcolor{lightgray}69.94 & 30.62 & 13.96  & 23.85  & 14.72 & \underline{22.51} \\
Fixed 5/6 &  \cellcolor{lightgray}40.61 & \textbf{46.56}  & \textbf{28.34} & 23.08 & 12.00 & 19.34  \\
Fixed 4/6 &  \cellcolor{lightgray}58.80 & \underline{41.40} & \underline{22.60} & \textbf{27.27} & \underline{14.87} & 22.01  \\
Fixed 3/6 &  \cellcolor{lightgray}\underline{72.64} & 30.16 & 15.56  & \underline{25.26} & \textbf{15.20} & \textbf{23.03}  \\
Proportional &  \cellcolor{lightgray}\textbf{82.56} & 11.47 & 5.25  & 12.01 & 8.49 & 14.33 \\
\bottomrule
\end{tabular}
}
\end{table}

\noindent\textbf{Formal memory capacity.}
As shown in Table~\ref{tab:ablation_temporary}, a formal memory capacity of 6 performs best on all five ingredient metrics, since more slots retain more confirmed regions as references for localization in later frames.

\begin{table}[t]
\centering
\caption{\textbf{Formal memory capacity.} 
We report \inlineColorbox{spatial}{\emph{spatial}}, \inlineColorbox{temporal}{\emph{temporal}}, and \inlineColorbox{spatiotemporal}{\emph{spatiotemporal}} metrics on \emph{Overall}. 
Best results are in \textbf{bold}, and second best are \underline{underlined}.
}
\vspace{-8pt}
\label{tab:ablation_temporary}
\resizebox{\linewidth}{!}{
\begin{tabular}{ccccccc}
\toprule
Capacity
& \cellcolor{spatial}{$\mathcal{J}\&\mathcal{F}$} & \cellcolor{spatial}{$\mathcal{J}\&\mathcal{F}_e$} & \cellcolor{spatial}{$\mathcal{J}\&\mathcal{F}_e^S$}  & \cellcolor{temporal}{tIoU} & \cellcolor{spatiotemporal}{vIoU} & \cellcolor{spatiotemporal}{$\mathcal{J}\&\mathcal{F}_v$} \\
\midrule
2 &  \cellcolor{lightgray}57.29 & 40.55 & \textbf{22.95} & \underline{26.94} & 14.47 & 21.66 \\
4 &  \cellcolor{lightgray}\underline{58.78} & \underline{40.95} & 21.72 & 26.75 & \underline{14.71} & \underline{21.82} \\
6 &  \cellcolor{lightgray}\textbf{58.80} & \textbf{41.40} & \underline{22.60} & \textbf{27.27} & \textbf{14.87}& \textbf{22.01}  \\
\bottomrule
\end{tabular}
}

\end{table}



\section{Conclusion}\label{sec:conclusion}
We introduced \ourtask, a task that traces an ingredient category through long, untrimmed cooking videos by segmenting it and recognizing its states in every frame, even once it is cut, mixed, or out of view.
To study it, we built \ourbenchmark, the first benchmark for this task, with state-annotated ingredient tracks over 158 full-length videos and target-present metrics that do not reward predicting absence.
\ourtask is challenging mostly due to sparse visibility and insufficient visual cues of the ingredients in long cooking videos.
We further proposed \ourmethod, combining state-aware sampling with state-guided memory to address these challenges. 
Its absolute scores, however, show that the task remains far from solved.

\noindent\textbf{Limitations.}
\ourbenchmark inherits VISOR's sparse annotations, which may omit inactive ingredient regions, and covers only egocentric kitchen videos.
\ourmethod also ignores the actions applied to the ingredient, which EPIC-KITCHENS narrations could provide.
\clearpage
\section*{LLM Usage Statement}
We used OpenAI (ChatGPT/GPT) and Anthropic (Claude) for reviewer-style feedback on the manuscript and assistance with editing and refining content created by the authors. AI assistance covered writing, experiments, dataset preparation and annotation, while the authors led all research ideation, methodological design, core implementation, and produced all figures via programmatic rendering and Microsoft PowerPoint. The authors thoroughly reviewed and verified all outputs, and take full responsibility for all submitted content.
{
    \small
    \bibliographystyle{ieeenat_fullname}
    \bibliography{main}
}

\clearpage
\setcounter{page}{1}
\maketitlesupplementary

\makeatletter
\setlength{\@dblfptop}{0pt}
\setlength{\@dblfpsep}{8pt}
\setlength{\@dblfpbot}{0pt plus 1fil}
\makeatother

In this supplementary material, we provide additional details and experimental analyses to complement the main paper. The content is organized as follows:

\begin{itemize}
    \item \textbf{\ourbenchmark Construction Details} (\cref{supp:dataset_construction}):
    We detail data alignment, ingredient vocabulary extraction, state-aware re-annotation, long-term track construction, the final annotation format, dataset statistics, and comparisons with related datasets.

    \item \textbf{Additional Implementation Details} (\cref{supp:implementation_details}):
    We describe training details, memory fusion and presence prediction, inference details, baseline adaptations and hyperparameter selection.

    \item \textbf{Additional Quantitative Analyses} (\cref{supp:experiments}):
    We provide multi-seed and paired bootstrap analyses, evaluations across temporal extents and completeness-filtered annotations, fine-grained state analyses, mixture membership evaluation, and analyses of presence and memory.

    \item \textbf{Qualitative analysis of ingredient tracing} (\cref{supp:qualitative}):
    We visualize per-state segmentation, long-term ingredient tracing, and representative failure cases.

    \item \textbf{\faGlobe~Interactive Website}
(\texttt{index.html}):
We provide a self-contained website that can be accessed
locally in a web browser. It features an interactive
ingredient and state browser, temporal visualizations
of ingredient tracks, an animated overview of \ourmethod,
and potential application scenarios. It further extends
the qualitative analysis with eight playable, side-by-side
comparisons across competing methods.
    
\end{itemize}

\appendix

\section{\ourbenchmark construction details}
\label{supp:dataset_construction}


\subsection{Data alignment}

VISOR~\cite{VISOR2022} provides pixel-level masks within short sub-sequences, each spanning three consecutive actions, extracted from the long, untrimmed egocentric cooking videos of EPIC-KITCHENS-100~\cite{damen2022rescaling}. Because masks of the same ingredient are thus scattered across sub-sequences, we use video identifiers and VISOR's frame correspondences to map each annotation back to its original frame in the full video, preserving the masks, mask IDs, and associated metadata. The aligned annotations follow the original video timeline across cooking stages, including intervals in which an ingredient disappears and later returns in a transformed state. We manually verify the alignment by inspecting mask overlays. No masks are added for unannotated frames, and predictions are evaluated only on VISOR-annotated frames.

\noindent\textbf{Annotation coverage and target-absent frames.} At each annotated frame, the ground-truth ingredient mask is the union of all retained masks labeled as containing the target ingredient. 
Frames with non-empty and empty target masks are treated as \textit{target-present} and \textit{target-absent}, respectively, for frame sampling, presence supervision, and evaluation.
VISOR~\cite{VISOR2022} annotates hands and active objects, so a  \textit{target-absent} frame may still contain a visible but unannotated target region. 
Such omissions can introduce incorrect negative labels during training and cause predictions of these regions to be counted as false positives during evaluation.
Nevertheless, we maintain consistency with VISOR's spatial annotations by retaining its masks as the basis for re-annotation, keeping the new ingredient and state labels traceable to their source regions and video context.

\subsection{Ingredient vocabulary extraction}
\label{sec:supp_vocabulary}

\begin{figure*}
    \centering
    \includegraphics[width=1.0\linewidth]{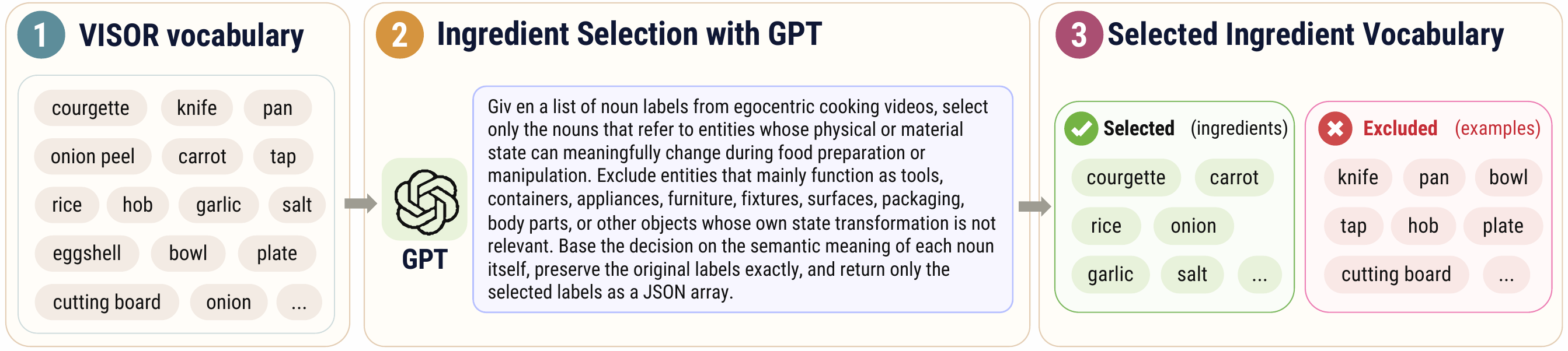}
    \caption{\textbf{GPT-assisted ingredient vocabulary selection.}
     Given the VISOR vocabulary, GPT identifies ingredient-related labels based on the potential for meaningful physical or material state changes during food preparation and cooking. The selected labels are then manually reviewed and supplemented by human annotators.}
    \label{fig:supp_gpt_selection}
\end{figure*}

VISOR~\cite{VISOR2022} contains segmentation annotations for various object categories, including ingredients, kitchen tools, containers, and other scene objects. 
For long-term ingredient tracing, we focus on ingredient-related labels, excluding those for non-target objects such as knives, plates, and tables. When different labels refer to the same ingredient across clips (e.g., \texttt{garlic} and \texttt{garlic clove}), we retain both and map them to a single canonical ingredient category. We also include labels for mixtures and dishes, such as \texttt{dough}, \texttt{soup}, and \texttt{pizza}, whose masks may contain ingredients not explicitly named in those labels.
We first extract the full VISOR vocabulary and prompt GPT to identify candidate ingredient-related labels, including those associated with transformations such as cutting, peeling, breaking, and mixing (Fig.~\ref{fig:supp_gpt_selection}). 
We then manually review the candidates and add overlooked labels, such as \texttt{onion peel} and \texttt{carrot end}. The resulting vocabulary covers solid and liquid ingredients, such as mushrooms, eggs, and water. 
Finally, we retain the masks associated with the selected labels and their metadata for state-aware re-annotation.

\subsection{State-aware re-annotation}
\label{sec:supp_state-aware-reannotation}

\noindent\textbf{Annotation fields.}
VISOR~\cite{VISOR2022} assigns an open-vocabulary entity name to each segmented mask. These names may change as ingredients undergo transformations. To maintain consistent ingredient identities across transformations, we introduce two annotation fields for each retained mask:
\begin{itemize}
    \item \textbf{Ingredient:} A list of ingredient categories associated with the segmented region, preserving their identities across transformations.
    \item \textbf{State:} A string describing the current physical or semantic form of the segmented region.
\end{itemize}
For example, a whole mushroom and mushroom pieces are both assigned Ingredient = \textit{[mushroom]}, while their State labels are \textit{intact mushroom} and \textit{mushroom piece(s)}, respectively. We retain these ingredient-specific state descriptions in the dataset and map them to shared states (\eg, \textit{intact} and \textit{pieces}) for model training. 

\noindent\textbf{One-to-many transformations.}
One-to-many transformations occur when an ingredient is divided into multiple parts, such as cutting a mushroom into pieces or shredding a carrot. An original VISOR mask ID may correspond to different states across frames, while a single mask may contain multiple coexisting states within a frame. We assign distinct state-specific IDs in the former case and split the mask into separate state-specific masks with distinct IDs in the latter. In both cases, the masks retain the same Ingredient category but have different State labels, distinguishing the ingredient's states while maintaining its identity.



\noindent\textbf{Many-to-one transformations.}
Many-to-one transformations occur when multiple ingredients are combined into a single region. While VISOR provides a single entity name for each mask, our Ingredient field allows multiple ingredient categories to be associated with the same mask.
For example, a mushroom-carrot mixture is annotated with Ingredient = [mushroom, carrot] and State = mixture. 
Annotators determine mixture membership from ingredient-addition events using both local interactions and broader video context. Action narrations are not used to determine membership. When an ingredient is added to  food in a pot, plate, or another destination, and the combined contents are represented by a single mask, the added ingredient is included in that mask's Ingredient list with State = mixture. Subsequent annotated frames are reviewed to verify this association. When the ingredient can no longer be visually distinguished, the observed transfer action and its aftermath provide supporting evidence, such as pouring oil into a pot containing food. The mixture is represented by a shared mask for its constituent ingredients, without assigning separate pixel boundaries to visually inseparable ingredients.

\noindent\textbf{Mask ID refinement and verification.}
We use the original VISOR~\cite{VISOR2022} masks as the spatial basis of our annotations and retain their mask IDs where applicable. For both cross-frame state changes and within-frame splits, we preserve the original ID for one state where possible, while other state-specific masks reuse IDs assigned to the same Ingredient–State combination within the video or receive new IDs. Within-frame splits partition an original VISOR mask into state-specific masks whose union preserves the source mask. Apart from these state-specific splits, the original VISOR pixel-level masks remain unchanged.
GPT assists ingredient-vocabulary selection and state-aware re-annotation. One annotator produced the initial labels, followed by three review passes over all annotated frames. Each frame was inspected using side-by-side views of the original image and its mask overlay, together with a legend of Ingredient and State labels. These reviews checked  ingredient assignments, state labels, mixture membership, and consistency across the video. When mixture membership remained unresolved after annotator discussion and AI-assisted review, the ingredient was excluded from the mask's Ingredient list.

\subsection{Long-term ingredient track construction}

\begin{figure*}[t]
    \centering
    \includegraphics[width=\linewidth]{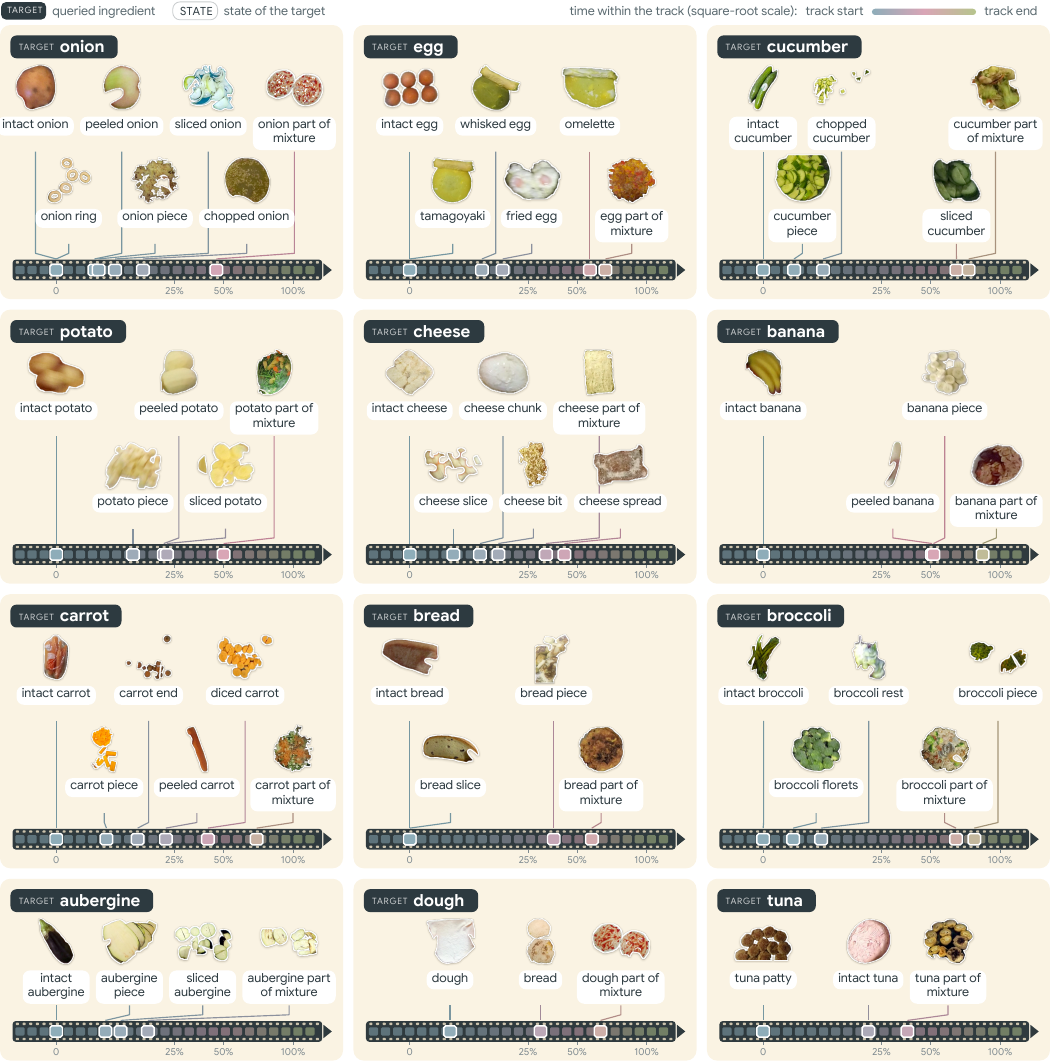}
    \caption{\textbf{Representative ingredient tracks in \ourbenchmark.} Twelve examples illustrate ingredient transformations and their associations with composite regions. Timeline markers indicate normalized track time on a square-root scale.}
    \label{fig:supp_state_atlas}
\end{figure*}

Following state-aware re-annotation, we construct one track per ingredient category in each video by grouping its annotated masks along the original video timeline.
Let $M_{t,i}$ denote the $i$-th segmentation mask at an annotated frame $t$, and $C_{t,i}$ the set of ingredient categories in its Ingredient field. For a target ingredient category $c$, we define its ground-truth mask at frame $t$ as
\begin{equation}
    M_t =
    \bigcup_{i: c \in C_{t,i}} M_{t,i},
    \label{eq:long_term_track}
\end{equation}
where $M_t$ combines all masks associated with ingredient $c$, consistent with \cref{sec:bench:formulation}. We retain the State labels of individual masks to distinguish different states within each track. 

\noindent\textbf{Multiple states of one ingredient.}
When an intact mushroom and mushroom pieces coexist in the same frame, we take the union of their masks to obtain the ground-truth ingredient mask for \textit{mushroom}, while retaining their distinct State labels.

\noindent\textbf{Mixtures of multiple ingredients.}
A mask representing a mushroom-carrot mixture is included in both the \textit{mushroom} and \textit{carrot} tracks because both categories appear in its Ingredient field. Thus, different ingredient tracks may share the same mixture pixels.

\noindent\textbf{Long-term temporal association.}
We organize the per-frame masks $M_t$ and their associated state annotations along the original video timeline, linking observations across actions and transformations. The tracks retain the original VISOR annotation timestamps without introducing masks for intermediate frames. 
Fig.~\ref{fig:supp_state_atlas} illustrates representative ingredient tracks spanning multiple states and composite regions.

\subsection{Final annotation format}

The final \ourbenchmark dataset combines the original video references and VISOR-derived segmentation masks with state-aware annotations and category-level ingredient tracks.
The JSON metadata is organized by video and records annotated frame identifiers, mask IDs, and the corresponding ingredient and state annotations.
Mask IDs link these semantic annotations to the spatial masks after state-specific refinement.
This representation supports the construction of long-term category-level ingredient tracks by linking masks associated with the same ingredient category across annotated frames, while retaining the State labels of individual masks. It also allows mixture masks to belong to multiple ingredient tracks, enabling the evaluation of both ingredient segmentation and state recognition across transformations.

\subsection{Dataset statistics}
\label{sec:supp_dataset_statistics}

\begin{table}[t]
\centering
\caption{Statistics of \ourbenchmark. Video durations are obtained from the official EPIC-KITCHENS-100 video metadata. Category and state counts in the All column are set unions, rather than sums of the splits. Target absence refers to annotation-level absence.}
\label{tab:supp_dataset_statistics}
\setlength{\tabcolsep}{4pt}
\renewcommand{\arraystretch}{1.08}
\resizebox{\linewidth}{!}{%
\begin{tabular}{lrrr}
\toprule
\textbf{Statistic} & \textbf{Train} & \textbf{Val} & \textbf{All} \\
\midrule
Source videos & 115 & 43 & 158 \\
Videos with ingredient queries & 113 & 41 & 154 \\
Total video duration (hours) & 24.76 & 6.59 & 31.36 \\
Mean video duration (min) & 12.92 & 9.20 & 11.91 \\
VISOR-annotated frames & 32,857 & 7,747 & 40,604 \\
Annotated frames in query-bearing videos & 32,761 & 7,673 & 40,434 \\
Video--ingredient queries & 756 & 268 & 1,024 \\
Ingredient categories & 191 & 110 & 219 \\
(Ingredient, state) pairs & 532 & 292 & 639 \\
\midrule
Target-present query--frames & 39,619 & 10,456 & 50,075 \\
Target-absent query--frames & 285,082 & 55,210 & 340,292 \\
Target-present ratio (\%) & 12.20 & 15.92 & 12.83 \\
\midrule
Queries with $\geq 2$ states & 424 & 158 & 582 \\
Queries with coexisting states & 234 & 81 & 315 \\
Queries containing \textit{mixture} & 322 & 125 & 447 \\
Queries with multi-ingredient regions & 368 & 141 & 509 \\
\bottomrule
\end{tabular}%
}
\end{table}

\noindent\textbf{Scale and video duration.}
As shown in Table~\ref{tab:supp_dataset_statistics}, \ourbenchmark comprises 158 videos (115 training and 43 validation), totaling 31.36 hours, with a mean duration of 11.91 minutes, a median of 7.19 minutes, and a range of 0.48--59.52 minutes. 
After ingredient filtering, 154 videos contain 1,024 video--ingredient queries, where each query corresponds to a target ingredient category within a video (a video--ingredient pair in the main paper) and represents a category-level ingredient track. The remaining four source videos contain 170 annotated frames but no retained ingredient queries.

\noindent\textbf{Source-video temporal statistics.}
To further characterize the temporal extent of ingredient tracks, we use the official VISOR timestamps to measure the elapsed time between the first and last target-present annotations in the source video. The median observation span is 3.25 minutes, with 51.07\% of tracks spanning over three minutes and 42.77\% over five minutes. Moreover, 86.04\% of ingredient tracks contain positive annotations across at least two VISOR sub-sequences. The input sequences contain a median of 156 frames, with a maximum of 1,319 frames and a median elapsed time of 1.42 seconds between adjacent input frames.

\begin{figure}
    \centering
    \includegraphics[width=1.0\linewidth]{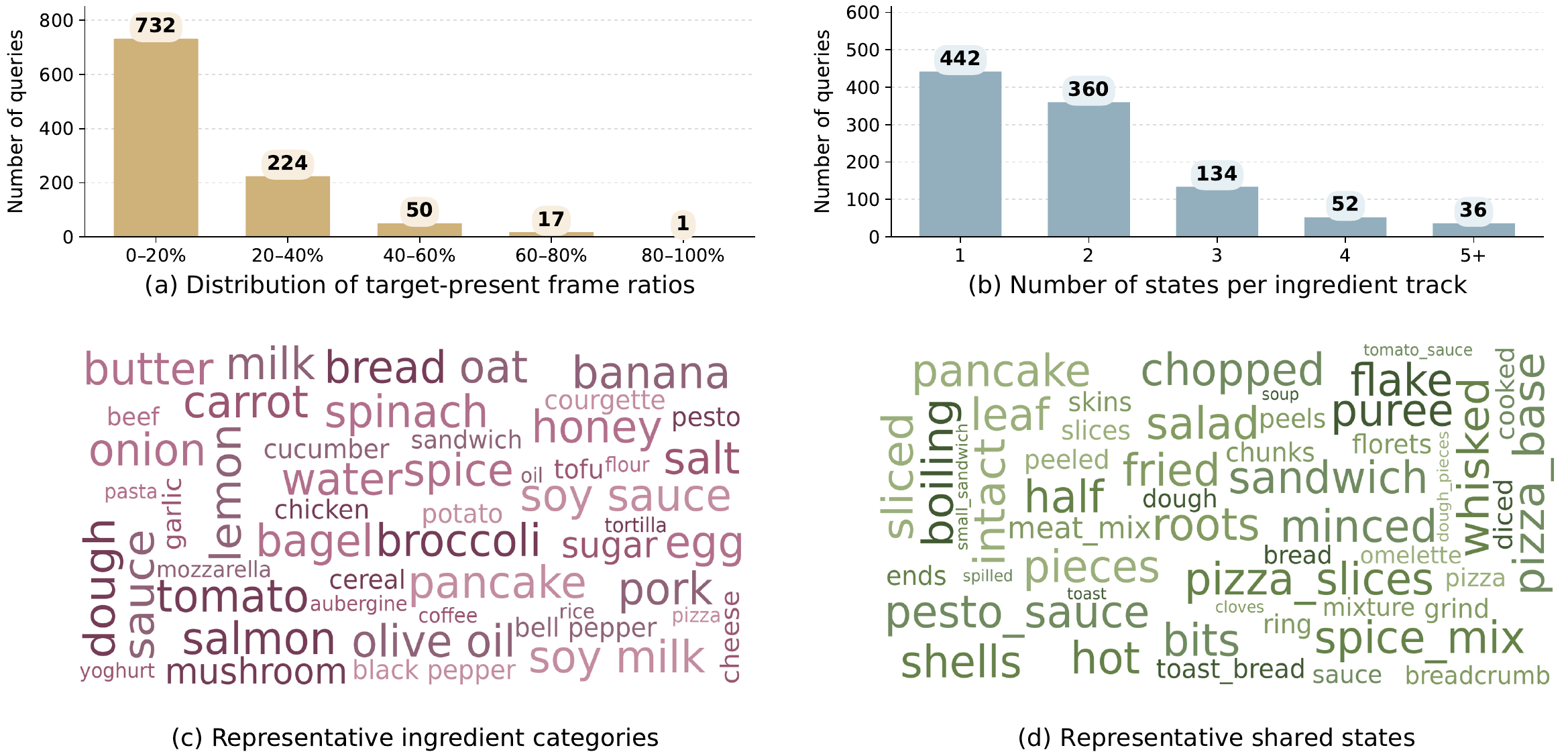}
    \caption{\textbf{Dataset statistics of \ourbenchmark.}
    (a) Distribution of target-present frame ratios.
    (b) Number of states per ingredient track.
    (c) Representative ingredient categories.
    (d) Representative shared states.
    Text sizes in (c) and (d) do not represent frequency.}
    \label{fig:supp_dataset_statistics}
\end{figure}

\noindent\textbf{Ingredient and state coverage.}
As detailed in Table~\ref{tab:supp_dataset_statistics}, the dataset contains 219 ingredient categories and 639 distinct (ingredient, state) pairs, corresponding to the ingredient-specific state count reported in the main paper. These pairs use 392 distinct raw state descriptions, which are mapped to 88 shared states for model training. Among the validation ingredient categories, 28 are absent from training (Unseen), while the remaining categories are Seen, resulting in 236 Seen and 32 Unseen validation queries. 
All annotated state descriptions of these 28 Unseen categories are mapped to the same shared vocabulary. 
The Seen/Unseen grouping is defined by ingredient category and does not indicate whether the associated shared states occur in training. Results are not reported separately for seen and unseen kitchens. 
Fig.~\ref{fig:supp_dataset_statistics} (c) and (d) illustrate representative ingredient categories and shared states, respectively. 

\noindent\textbf{Target annotations.}
As reported in Table~\ref{tab:supp_dataset_statistics}, only 50,075 of 390,367 query--frame pairs  (12.83\%) contain non-empty ingredient masks. Fig.~\ref{fig:supp_dataset_statistics} (a) further shows that 732 of 1,024 queries (71.48\%) have  target-present annotations in at most 20\% of their annotated frames. In validation, 55,210 of 65,666 query--frame pairs (84.08\%) have empty ground-truth masks. Target absence is annotation-based and does not necessarily imply visual absence, as VISOR primarily annotates actively manipulated objects.

\noindent\textbf{State and composition diversity.}
Fig.~\ref{fig:supp_dataset_statistics} (b) shows that 582 queries (56.84\%) contain at least two distinct ingredient states. Among 50,075 target-present query--frame pairs, 21,250 (42.44\%) involve the \textit{mixture} state, while 4,065 (8.12\%) contain multiple states simultaneously. 
Table~\ref{tab:supp_dataset_statistics} also reports 509 queries containing masks associated with multiple ingredient categories. 
These masks may carry State labels other than \textit{mixture}, such as \textit{pizza}.

\subsection{Comparison with related datasets}
\label{app:dataset_comparison}

\begin{table*}[t]
\centering
\begingroup
\footnotesize
\setlength{\tabcolsep}{4pt}
\renewcommand{\arraystretch}{1.15}
\setlength{\aboverulesep}{0pt}
\setlength{\belowrulesep}{0pt}

\newcommand{\venuetag}[1]{{\color{black!45}\tiny\,#1}}

\arrayrulecolor{moomInk}
\resizebox{\textwidth}{!}{%
\begin{tabular}{@{}l rrr rrcc cc l@{}}
\toprule

\cellcolor{moomCream!55}
& \multicolumn{3}{c}{\cellcolor{moomCream!80}\textbf{Scale}}
& \multicolumn{4}{c}{\cellcolor{moomBlue!40}\textbf{Annotation}}
& \multicolumn{2}{c}{\cellcolor{moomPink!40}\textbf{Lifecycle}}
& \cellcolor{moomOlive!45} \\

\cellcolor{moomCream!55}\textbf{Dataset}
& \cellcolor{moomCream!55}Videos
& \cellcolor{moomCream!55}Ann.\ frames
& \cellcolor{moomCream!55}Avg.\ len.
& \cellcolor{moomBlue!15}Masks/frame
& \cellcolor{moomBlue!15}Ann.\ fps
& \cellcolor{moomBlue!15}Ego.
& \cellcolor{moomBlue!15}Granularity
& \cellcolor{moomPink!15}State
& \cellcolor{moomPink!15}Mix.
& \cellcolor{moomOlive!45}\textbf{Focus} \\

\arrayrulecolor{moomGrey}
\midrule
\arrayrulecolor{moomInk}


VISOR \venuetag{NeurIPS'22}
& 179 & 50,729 & 12.1 min
& 5.3 & 0.4 & \cmark & Semantic
& \xmark & \xmark
& Hand--object interaction \\

ActionVOS \venuetag{ECCV'24}
& 13,672 & 31.9K & 3.9 s
& 5.4 & 0.6 & \cmark & Semantic
& \xmark & \xmark
& Active objects in actions \\

VOST \venuetag{CVPR'23}
& 713 & 75,547 & 21.2 s
& 2.3 & 5 & \cmark & Instance
& \xmark & \xmark
& Object transformation \\

VSCOS (eval.) \venuetag{ICCV'23}
& 98 & 1,254 & 8.35 s$^\dagger$
& 1.0$^\dagger$ & 1$^\dagger$ & \cmark & Instance
& \xmark & \xmark
& State-changing objects \\

M$^3$-VOS \venuetag{CVPR'25}
& 471 & 202,577 & 14.34 s
& \xmark & 30 & \xmark & Instance
& \cmark & \xmark
& Phase transitions \\

EgoTracks \venuetag{NeurIPS'23}
& 5,708 & 10.3M & 6.1 min
& \textit{box} & 5 & \cmark & Instance
& \xmark & \xmark
& Long-term re-detection \\

HD-EPIC (VOS) \venuetag{CVPR'25}
& 1,000 & 20,548 & 9.35 min
& \xmark & \xmark & \cmark & Instance
& \xmark & \xmark
& Long-term VOS \\

VOST-TAS \venuetag{NeurIPS'25}
& 57 & \xmark & 22.3 s
& \xmark & 5 & \cmark & Instance
& \cmark & \xmark
& State-change description \\

OSCaR \venuetag{NAACL'24}
& 14,084 & \xmark & 8 s
& \xmark & \xmark & \cmark & Text
& \cmark & \xmark
& State-change captioning \\

HowToChange (eval.) \venuetag{CVPR'24}
& 5,423 & \xmark & 41.5 s
& \xmark & \xmark & \xmark & Temporal
& \cmark & \xmark
& State-change localization \\

Long-RVOS \venuetag{CVPR'26}
& 2,193 & 793K & 60.3 s
& 2.6 & 6 & \pmark & Instance
& \xmark & \xmark
& Long-term referring \\

EgoMask-Train \venuetag{ICCV'25}
& 2,624 & 971K & 6.2 min
& \xmark & 1 & \cmark & Instance
& \xmark & \xmark
& Egocentric referring \\

EgoMask \venuetag{ICCV'25}
& 315 & \xmark & 61.8 s
& \xmark & \xmark & \cmark & Instance
& \xmark & \xmark
& Egocentric referring \\


\rowcolor{moomMint!55}
\textbf{\ourbenchmark\ (ours)}
& 158
& 23,929
& 11.9 min
& 1.4
& 0.2
& \cmark
& Ingredient presence
& \cmark
& \cmark
& \textbf{Ingredient tracing} \\

\bottomrule
\end{tabular}%
}
\endgroup

\caption{
\textbf{Comparison with related video datasets.}
We compare dataset scale, annotation granularity, and support for explicit states and multi-ingredient mask associations.
\emph{Semantic}, \emph{Instance}, and \emph{Ingredient presence} denote class-level segmentation, instance-level annotation, and category-level ingredient tracing across transformations, respectively.
\emph{Text}, \emph{box}, and \emph{Temporal} denote text-only, bounding-box, and temporal-interval annotations, respectively.
\emph{State} indicates explicit state annotations, including initial/final phase labels in M$^3$-VOS and initial/transitioning/end labels in HowToChange.
\emph{Mix.} indicates whether a single mask can be associated with multiple ingredient categories.
\cmark\ and \pmark\ indicate available and partially available information, respectively; \xmark\ indicates unavailable, unreported, or inapplicable information.
For \ourbenchmark, annotation statistics count 23,929 frames containing retained ingredient masks (0.21 fps), while the benchmark retains all 40,604 VISOR-annotated frames (0.36 fps).
Video counts for ActionVOS, VSCOS, M$^3$-VOS, EgoTracks, HowToChange, and OSCaR refer to clips.
VSCOS and HowToChange statistics refer to their evaluation sets; the HowToChange count follows the official release.
$^\dagger$VSCOS mean duration and masks per frame are computed from the official evaluation release, while its annotation rate follows the protocol reported in the original paper.
HD-EPIC statistics refer to its long-term VOS benchmark, with duration measured between the first and last annotated frames.
}
\label{tab:dataset_comparison}
\end{table*}
Table~\ref{tab:dataset_comparison} compares \ourbenchmark with related video segmentation and state-change datasets in terms of scale, annotation granularity, and support for explicit state annotations and multi-ingredient mask associations.
VSCOS~\cite{yu2023vscos} addresses object segmentation through state changes, with masks provided only for the first and last frames of each training clip.
M$^3$-VOS~\cite{chen2025m3vos} covers phase transitions and annotates each object's initial and final phases, while HowToChange~\cite{xue2024learning} provides temporal annotations for initial, transitioning, and end states.
While VISOR provides annotations over long source videos, its VOS benchmark uses short sub-sequences spanning three consecutive actions. In contrast, \ourbenchmark organizes category-level ingredient tracks along the original video timeline, preserving ingredient identities across transformations and associating shared mixture regions with their constituent ingredients.
We omit corpus-level statistics for EPIC-KITCHENS-100~\cite{damen2022rescaling} and Ego4D~\cite{grauman2022ego4d}, because their full video collections are not uniformly annotated for the segmentation and state-change tasks considered here. Instead, we report statistics for relevant task-specific benchmarks, such as VISOR and EgoTracks.

\section{Additional implementation details}
\label{supp:implementation_details}

\noindent\textbf{Training details.}
All configurations in Table~\ref{tab:ablation_modules} use the same state classification head and target-union loss. For configurations with SGM, we additionally supervise the quality estimator during training.
State supervision applies only to queries matched to annotated state regions, without introducing an additional background state.
During training, the differentiable union in Eq.~\ref{eq:union} is implemented as
\begin{equation}
    \hat M_t(x)
    = 1-\prod_{i\in\mathcal I_t}
    \left[1-\sigma\!\left(z_{t,i}(x)\right)\right],
    \label{eq:supp_soft_union}
\end{equation}
where $z_{t,i}(x)$ is the mask logit at pixel $x$, and $\mathcal I_t$ denotes the matched queries in frame $t$.
The union is evaluated stably in logit space without additional confidence weighting.
The target-union loss uses only the final decoder output and is averaged over valid target-present frames, excluding unknown and padded pixels.
Sampling uses ordered VISOR-frame indices, with $t_a\pm1$ denoting adjacent entries.
 
For a training video--ingredient query with $L$ provided frames and at least one target-present frame, \texttt{sampling\_step=256} creates $\lceil L/256\rceil$ dataset entries, each yielding a six-frame sample.
Memory, tracking state, and temporal caches are reset to empty for each training sample.
Frames are processed chronologically using read-before-write memory with detached records. 
During both training and inference, memory admission and cross-frame confirmation use predicted quality scores and appearance similarity.
For the quality target in Eq.~\ref{eq:iou_supervise}, each ground-truth state mask is the union of all regions of the target ingredient assigned to that state.
The quality threshold governs memory updates, while current-frame outputs are filtered by object probability.
Pending records have no temporal expiry; when capacity is exceeded, the highest-quality unconfirmed observations are retained.
Appearance similarity thresholds are 0.8 for cross-frame confirmation and 0.9 for duplicate suppression.

\noindent\textbf{Method details.}
The memory reader and presence branch use 256-dimensional features and eight attention heads.
For a current-frame token $f$ and the available memory tokens $h_j$, let $c_f=\max_j\cos(f,h_j)$.
The residual function $G(f,r)$ in \cref{sec:method:memory} is
\begin{equation}
\begin{aligned}
    \eta_f &= \operatorname{sg}\!\left(
        \max\{\operatorname{RMS}(f),10^{-6}\}\right),\\
    g_f &= \sigma\!\left(w_g^\top[\bar f;r;c_f]+b_g\right),\\
    d_f &= W_o\!\left[\tanh(W_i\bar f)\odot\tanh(r)\right],\\
    G(f,r) &= \gamma\,\eta_f\,g_f\,\tanh(d_f),
\end{aligned}
\label{eq:supp_residual_fusion}
\end{equation}
where $\bar f$ denotes non-affine layer normalization, RMS is computed over channels, and $\operatorname{sg}$ denotes stop-gradient.
The projections $W_i,W_o\in\mathbb{R}^{256\times256}$ are bias-free, $g_f$ is a scalar gate, and $\gamma$ is a fixed residual scaling factor.
The residual satisfies $\operatorname{RMS}(G(f,r))\leq\gamma\eta_f$.
We initialize $W_o$, $w_g$, and $b_g$ to zero, giving an initially zero residual.
When no memory tokens are available, $G=0$.

To predict frame-level presence $p_t$, a learned query initialized from $\mathcal N(0,0.02^2)$ is conditioned by adding a linear projection of the mean of valid encoded text tokens.
It attends to the layer-normalized visual tokens from all scales of the current-frame multimodal encoder output, before memory fusion, with padded tokens masked out.
The attention output is added to the conditioned query and passed through layer normalization, a $256\!\rightarrow\!256$ linear layer, GELU, and a $256\!\rightarrow\!1$ linear layer, followed by sigmoid.
The final linear layer has zero-initialized weights and bias $\log 19$, giving $p_t=0.95$ at initialization.
Each candidate's object probability is the product of $p_t$ and its conditional local object probability.

\noindent\textbf{Inference details.}
In \ourbenchmark, full-video inference refers to processing all provided VISOR-annotated frames along the original video timeline, rather than individual VISOR sub-sequences.
All compared methods use this sequence for full-video inference and evaluation without further temporal subsampling.
For \ourmethod, images are resized to a shorter side of 360 pixels and processed by the backbone and multimodal encoder in six-frame chunks.
Proposal generation and subsequent decoding proceed frame by frame, with the temporal decoder using the current frame and up to five past frames.
Tracking history, the temporal cache, and the state-guided memory are initialized independently for each query and retained across encoding chunks.
Mask logits are restored to the original resolution and binarized at zero.
Cross-state overlaps are resolved using mask probabilities weighted by object and state confidence before merging state masks into the ingredient mask.
An empty mask is returned if no candidate has an object probability of at least 0.20.
Full validation over 268 queries and 65,666 query--frame pairs takes approximately 50 minutes on two NVIDIA A100 GPUs.

\noindent\textbf{Baseline adaptation.}
All baselines use ingredient-name prompts and retain their native segmentation architectures. ReferDINO~\cite{liang2025referdino} and ReferMo~\cite{liang2026longrvos} train LoRA adapters and task-specific modules. ReferFormer~\cite{wu2022language} fine-tunes its visual backbone and prediction modules with the text encoder frozen, while GLUS~\cite{lin2025glus} trains language-model LoRA and segmentation modules. SAMWISE~\cite{cuttano2025samwise} trains its lightweight adaptation modules and added state components, whereas SAM3~\cite{carion2026sam} fine-tunes its decoder, segmentation heads, and state classification head with frozen backbones. All methods use six-frame training samples.

\noindent\textbf{Hyperparameter selection.}
We use the official VISOR training/validation split~\cite{VISOR2022}, consistent with prior VISOR-based evaluation such as ActionVOS~\cite{ouyang2024actionvos}, as test annotations are not publicly available. For \ourmethod, the optimizer, learning-rate schedule, weight decay, LoRA rank, clip length, and object-probability threshold follow ReferDINO~\cite{liang2025referdino}. 
The MemTrace-specific thresholds and coefficients reported in Sec.~\ref{sec:exp} were set empirically during method development, with $\epsilon=10^{-4}$ used for numerical stability. We use $K=6$ by default and evaluate alternative capacities and sampling ratios in the ablation studies, keeping these thresholds and coefficients fixed.

\section{Additional quantitative analyses}
\label{supp:experiments}

\begin{table*}[!t]
\centering

\caption{\textbf{Results across three random seeds on \ourbenchmark.}
Mean $\pm$ standard deviation over seeds 0, 42, and 123. We evaluate \inlineColorbox{spatial}{\emph{spatial}}, \inlineColorbox{temporal}{\emph{temporal}}, and \inlineColorbox{spatiotemporal}{\emph{spatiotemporal}} metrics on the full validation set (\emph{Overall}) and \emph{Seen}/\emph{Unseen} subsets. Temporal and spatiotemporal metrics evaluate ingredient localization over the full timeline. The spatial metrics also report $\mathcal{J}\&\mathcal{F}_e^S$ to measure segmentation when the corresponding state is present. \inlineColorbox{lightgray}{$\mathcal{J}\&\mathcal{F}$} can be inflated by predicting mainly empty masks and we report \textit{Empty prediction} for reference. Best and second-best results are \textbf{bold} and \underline{underlined}, respectively.}

\label{tab:supp_multiseed}
\vspace{-5pt}
\resizebox{\textwidth}{!}{%
\begin{tabular}{lcccccc|cccccc|cccccc}
\toprule
\multirow{2}{*}{\textbf{Method}} &
\multicolumn{6}{c|}{\textbf{Overall}} &
\multicolumn{6}{c|}{\textbf{Seen}} &
\multicolumn{6}{c}{\textbf{Unseen}} \\
\cmidrule(lr){2-7} \cmidrule(lr){8-13} \cmidrule(lr){14-19}
& \cellcolor{spatial}{$\mathcal{J}\&\mathcal{F}$} & \cellcolor{spatial}{$\mathcal{J}\&\mathcal{F}_e$} & \cellcolor{spatial}{$\mathcal{J}\&\mathcal{F}_e^S$} & \cellcolor{temporal}{tIoU} & \cellcolor{spatiotemporal}{vIoU} & \cellcolor{spatiotemporal}{$\mathcal{J}\&\mathcal{F}_v$} & \cellcolor{spatial}{$\mathcal{J}\&\mathcal{F}$} & \cellcolor{spatial}{$\mathcal{J}\&\mathcal{F}_e$} & \cellcolor{spatial}{$\mathcal{J}\&\mathcal{F}_e^S$} & \cellcolor{temporal}{tIoU} & \cellcolor{spatiotemporal}{vIoU} & \cellcolor{spatiotemporal}{$\mathcal{J}\&\mathcal{F}_v$} & \cellcolor{spatial}{$\mathcal{J}\&\mathcal{F}$} & \cellcolor{spatial}{$\mathcal{J}\&\mathcal{F}_e$} & \cellcolor{spatial}{$\mathcal{J}\&\mathcal{F}_e^S$} & \cellcolor{temporal}{tIoU} & \cellcolor{spatiotemporal}{vIoU} & \cellcolor{spatiotemporal}{$\mathcal{J}\&\mathcal{F}_v$} \\
\midrule
\emph{Empty prediction} & \cellcolor{lightgray}\emph{82.65} & \emph{0.0} & \emph{0.0} & \emph{0.0} & \emph{0.0} & \emph{0.0} & \cellcolor{lightgray}\emph{82.28} & \emph{0.0} & \emph{0.0} & \emph{0.0} & \emph{0.0} & \emph{0.0} & \cellcolor{lightgray}\emph{85.39} & \emph{0.0} & \emph{0.0} & \emph{0.0} & \emph{0.0} & \emph{0.0} \\
\midrule

ReferFormer {\tiny [CVPR'22]}
& \cellcolor{lightgray}37.42$\pm$2.40 & 37.83$\pm$0.32 & 17.11$\pm$0.93 & 21.89$\pm$0.30 & 10.14$\pm$0.32 & 19.14$\pm$0.80 & \cellcolor{lightgray}37.38$\pm$2.36 & 37.88$\pm$0.46 & 16.79$\pm$1.02 & 22.25$\pm$0.32 & 10.38$\pm$0.31 & 19.62$\pm$0.73 & \cellcolor{lightgray}37.71$\pm$2.68 & 37.43$\pm$1.25 & 19.66$\pm$0.28 & 19.20$\pm$0.46 & 8.36$\pm$0.52 & 15.64$\pm$1.36 \\
ReferDINO {\tiny [ICCV'25]}
& \cellcolor{lightgray}55.88$\pm$0.72 & \underline{40.48}$\pm$0.05 & \underline{21.32}$\pm$0.76 & \underline{25.51}$\pm$0.28 & 14.38$\pm$0.12 & \textbf{21.77}$\pm$0.15 & \cellcolor{lightgray}55.94$\pm$0.53 & \underline{40.50}$\pm$0.15 & \underline{21.34}$\pm$0.58 & \underline{25.72}$\pm$0.34 & \underline{14.68}$\pm$0.11 & \textbf{22.31}$\pm$0.14 & \cellcolor{lightgray}55.45$\pm$2.34 & \underline{40.34}$\pm$0.70 & \underline{21.13}$\pm$2.20 & \underline{23.99}$\pm$0.47 & 12.19$\pm$0.20 & 17.73$\pm$0.25 \\
SAMWISE {\tiny [CVPR'25]}
& \cellcolor{lightgray}63.23$\pm$4.05 & 24.22$\pm$2.64 & 11.15$\pm$0.97 & 21.22$\pm$1.59 & 10.06$\pm$0.47 & 18.85$\pm$1.29 & \cellcolor{lightgray}63.10$\pm$4.00 & 24.73$\pm$2.55 & 11.22$\pm$0.99 & 21.57$\pm$1.39 & 10.39$\pm$0.40 & 19.46$\pm$1.21 & \cellcolor{lightgray}64.17$\pm$4.50 & 20.46$\pm$3.58 & 10.55$\pm$1.29 & 18.68$\pm$3.30 & 7.60$\pm$1.13 & 14.36$\pm$1.86 \\
GLUS {\tiny [CVPR'25]}
& \cellcolor{lightgray}\textbf{74.32}$\pm$4.78 & 19.52$\pm$7.37 & 15.66$\pm$3.16 & 22.97$\pm$3.39 & 9.74$\pm$2.25 & 9.81$\pm$3.91 & \cellcolor{lightgray}\textbf{74.41}$\pm$4.64 & 19.12$\pm$7.37 & 15.70$\pm$3.23 & 23.28$\pm$3.45 & 9.73$\pm$2.33 & 9.46$\pm$3.96 & \cellcolor{lightgray}\underline{73.63}$\pm$5.89 & 22.48$\pm$7.60 & 15.40$\pm$2.77 & 20.64$\pm$2.96 & 9.87$\pm$1.70 & 12.60$\pm$3.75 \\
ReferMo {\tiny [CVPR'26]}
& \cellcolor{lightgray}69.03$\pm$1.55 & 28.19$\pm$0.89 & 20.28$\pm$0.10 & 24.06$\pm$0.06 & 13.79$\pm$0.20 & 13.50$\pm$0.96 & \cellcolor{lightgray}68.96$\pm$1.38 & 28.55$\pm$0.81 & 20.72$\pm$0.18 & 24.20$\pm$0.03 & 14.06$\pm$0.27 & 13.53$\pm$0.85 & \cellcolor{lightgray}69.51$\pm$2.80 & 25.51$\pm$1.88 & 17.05$\pm$0.53 & 23.05$\pm$0.51 & 11.78$\pm$0.29 & 13.29$\pm$2.03 \\
SAM3 {\tiny [ICLR'26]}
& \cellcolor{lightgray}\underline{71.56}$\pm$2.91 & 30.97$\pm$3.74 & 16.46$\pm$3.06 & 25.31$\pm$1.96 & \underline{14.40}$\pm$0.99 & 20.09$\pm$1.60 & \cellcolor{lightgray}\underline{70.95}$\pm$3.10 & 30.69$\pm$3.45 & 16.35$\pm$2.90 & 25.71$\pm$2.06 & 14.40$\pm$1.01 & 20.13$\pm$1.66 & \cellcolor{lightgray}\textbf{76.09}$\pm$1.56 & 33.04$\pm$6.03 & 17.33$\pm$4.50 & 22.40$\pm$1.43 & \textbf{14.39}$\pm$1.25 & \textbf{19.85}$\pm$1.53 \\
\textbf{\ourmethod (Ours)   }
& \cellcolor{lightgray}57.02$\pm$2.82 & \textbf{41.89}$\pm$1.18 & \textbf{23.74}$\pm$1.54 & \textbf{26.63}$\pm$0.61 & \textbf{14.55}$\pm$0.36 & \underline{21.62}$\pm$0.35 & \cellcolor{lightgray}56.94$\pm$2.83 & \textbf{42.01}$\pm$1.27 & \textbf{23.54}$\pm$1.59 & \textbf{26.70}$\pm$0.55 & \textbf{14.76}$\pm$0.32 & \underline{21.98}$\pm$0.32 & \cellcolor{lightgray}57.55$\pm$2.98 & \textbf{41.02}$\pm$0.64 & \textbf{25.37}$\pm$1.28 & \textbf{26.15}$\pm$1.48 & \underline{12.96}$\pm$0.87 & \underline{18.97}$\pm$1.24 \\
\bottomrule
\end{tabular}%
}
\end{table*}

\subsection{Main comparison}

\noindent\textbf{Results over multiple runs.}
Table~\ref{tab:supp_multiseed} reports the mean and standard deviation over three runs with random seeds 0, 42, and 123. On Overall, \ourmethod achieves the highest mean $\mathcal{J}\&\mathcal{F}_e$, $\mathcal{J}\&\mathcal{F}_e^S$, and tIoU, exceeding ReferDINO~\cite{liang2025referdino} by 1.41, 2.42, and 1.12 points, respectively. These gains are also observed on Seen and Unseen, with larger improvements on Unseen in state-level segmentation (+4.24) and tIoU (+2.16). \ourmethod also achieves the highest mean vIoU and ranks second in $\mathcal{J}\&\mathcal{F}_v$ on Overall.
With metrics averaged across seeds and video--ingredient queries, \ourmethod achieves higher frame-level target-presence recall (77.11\% vs.\ 74.45\%) and a lower false-positive rate (41.46\% vs.\ 43.01\%) than ReferDINO~\cite{liang2025referdino}, while producing fewer non-empty predictions (48.56\% vs.\ 49.81\%). 

\noindent\textbf{Paired bootstrap analysis.}
Using the runs in Table~\ref{tab:comparison}, we perform 10,000 paired video-level bootstrap resamples, retaining all ingredient queries associated with each sampled video and following the original metric aggregation.
Table~\ref{tab:paired_bootstrap} reports performance differences with 95\% confidence intervals.
The intervals for tIoU lie entirely above zero against all six baselines. Compared with ReferDINO, \ourmethod improves $\mathcal{J}\&\mathcal{F}_e^S$ and tIoU by 2.35 and 2.15,
with confidence intervals of $[0.80, 3.95]$ and $[1.12, 3.23]$, respectively.

\begin{table}[t]
\centering
\caption{\textbf{Paired bootstrap analysis on \ourbenchmark.}
Performance differences between \ourmethod and each baseline
with 95\% video-level bootstrap confidence intervals.
Bold indicates same-metric intervals entirely above zero.}
\label{tab:paired_bootstrap}
\vspace{-5pt}
\resizebox{\linewidth}{!}{%
\begin{tabular}{lccccc}
\toprule
\textbf{Baseline} &
$\Delta\mathcal{J}\&\mathcal{F}_e$ &
$\Delta\mathcal{J}\&\mathcal{F}_e^S$ &
$\Delta$tIoU &
$\Delta$vIoU &
$\Delta\mathcal{J}\&\mathcal{F}_v$ \\
\midrule
ReferFormer
& \textbf{+3.83 [1.34, 6.35]}
& \textbf{+6.14 [3.75, 8.52]}
& \textbf{+5.24 [3.59, 7.02]}
& \textbf{+4.63 [3.48, 5.93]}
& \textbf{+2.23 [0.88, 3.70]} \\
ReferDINO
& +0.90 [$-1.07$, 2.81]
& \textbf{+2.35 [0.80, 3.95]}
& \textbf{+2.15 [1.12, 3.23]}
& +0.43 [$-0.13$, 1.02]
& +0.06 [$-0.82$, 0.90] \\
SAMWISE
& \textbf{+16.09 [13.61, 18.65]}
& \textbf{+11.30 [9.47, 13.15]}
& \textbf{+5.58 [3.62, 7.92]}
& \textbf{+4.35 [2.99, 5.95]}
& \textbf{+2.25 [0.47, 4.22]} \\
GLUS
& \textbf{+23.58 [19.06, 27.69]}
& +9.86 [6.59, 12.87]
& \textbf{+6.31 [3.17, 9.80]}
& \textbf{+6.27 [4.51, 8.24]}
& +13.59 [9.81, 17.42] \\
ReferMo
& \textbf{+12.64 [8.89, 16.56]}
& +2.46 [$-2.06$, 6.63]
& \textbf{+3.15 [1.14, 5.53]}
& +1.36 [$-0.48$, 3.32]
& +7.30 [3.42, 11.48] \\
SAM3
& \textbf{+10.29 [6.20, 14.28]}
& \textbf{+5.93 [2.44, 8.96]}
& \textbf{+2.58 [0.45, 4.79]}
& +0.50 [$-1.50$, 2.38]
& +1.91 [$-0.97$, 4.74] \\
\bottomrule
\end{tabular}}
\vspace{-5pt}
\end{table}

\begin{figure}[t]
    \centering
    \includegraphics[width=1.0\linewidth]{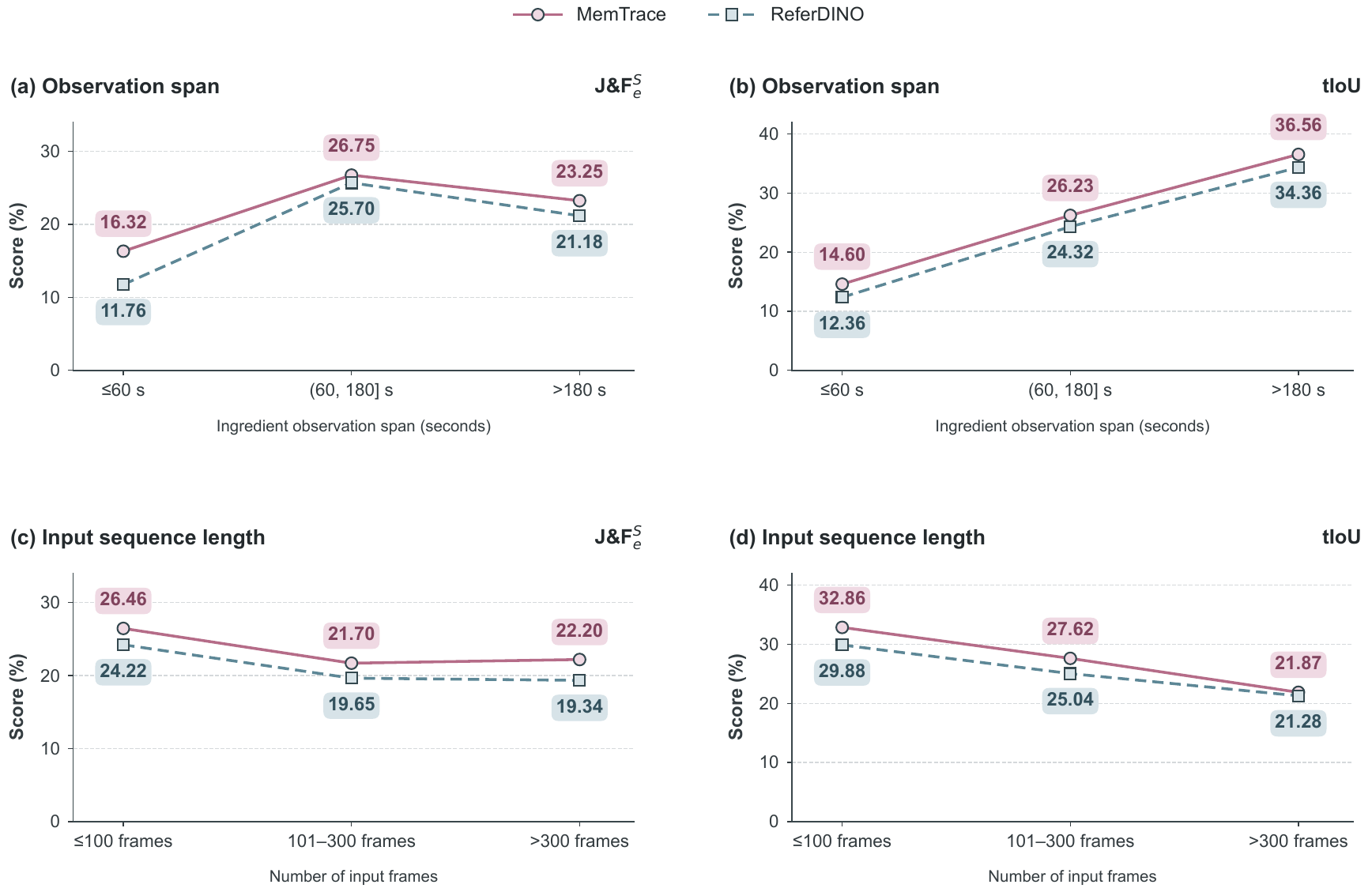}
    \vspace{-15pt}
    \caption{\textbf{Performance by observation span and input sequence length.}
    (a, b) state-level segmentation and temporal localization across ingredient observation spans measured using source-video timestamps.
    (c, d) Performance across different numbers of input frames. The three subsets contain 87, 56, and 125 queries in (a, b), and 59, 139, and 70 queries in (c, d), respectively.}
\label{fig:temporal_analysis}
\end{figure}

\noindent\textbf{Performance by observation span and input sequence length.}
Fig.~\ref{fig:temporal_analysis} compares \ourmethod and ReferDINO across different ingredient observation spans and input sequence lengths.
\ourmethod improves both $\mathcal{J}\&\mathcal{F}_e^S$ and tIoU across all subsets, with paired 95\% confidence intervals for tIoU above zero across all three observation-span subsets.
For ingredient tracks spanning over three minutes, \ourmethod improves $\mathcal{J}\&\mathcal{F}_e^S$ and tIoU by 2.06 and 2.20, respectively.
The improvement in state-level segmentation is maintained on sequences exceeding 300 input frames (+2.86, 95\% CI $[1.18, 4.08]$), while the gain in tIoU decreases to 0.59.

\noindent\textbf{Evaluation on completeness-filtered annotations.}
\label{sec:completeness-filter}
Incomplete VISOR~\cite{VISOR2022} annotations may penalize predictions of visible but unlabeled ingredient regions, affecting method comparisons. VISOR reports that 91.1\% of object annotations are exhaustive, 4.1\% are inexhaustive, and 4.8\% are inconclusive. 
Since \ourbenchmark inherits VISOR's pixel-level masks, we match each object mask marked as inexhaustive or inconclusive to its corresponding retained ingredient region in the same frame. Pixels within the matched region are marked as unknown and ignored in mask supervision and evaluation for every affected state. Partially affected state masks retain their remaining valid pixels and state labels. If an entire state mask becomes unknown, its mask and state label are excluded for that frame. If all annotated regions of the target ingredient become unknown, the corresponding video–ingredient frame is excluded from supervision and evaluation. Flagged object masks not retained during ingredient selection do not affect \ourbenchmark. We apply the same filtering procedure to training and validation and retrain all compared methods.
Table~\ref{tab:complete_0.91} reports the filtered evaluation results. \ourmethod achieves the highest $\mathcal{J}\&\mathcal{F}_e$ and $\mathcal{J}\&\mathcal{F}_e^S$ across Overall, Seen, and Unseen, outperforming ReferDINO~\cite{liang2025referdino} by 2.40 and 1.40 points overall. These gains increase to 6.04 and 6.53 points on Unseen, respectively. \ourmethod also achieves the highest Overall tIoU and vIoU, while ranking second in $\mathcal{J}\&\mathcal{F}_v$. These results support the effectiveness of \ourmethod in ingredient localization and state-level segmentation under the completeness-filtered evaluation.

\begin{table*}[t!]
\centering
\caption{\textbf{Evaluation on completeness-filtered annotations of \ourbenchmark.}
All methods are retrained and evaluated with flagged ingredient-mask regions treated as \emph{unknown}, following the filtering protocol in Sec.~\ref{sec:completeness-filter}.
We report \inlineColorbox{spatial}{\emph{spatial}}, \inlineColorbox{temporal}{\emph{temporal}}, and \inlineColorbox{spatiotemporal}{\emph{spatiotemporal}} metrics. Best and second-best results are \textbf{bold} and \underline{underlined}, respectively.}
\label{tab:complete_0.91}
\vspace{-5pt}
\resizebox{\textwidth}{!}{%
\begin{tabular}{lcccccc|cccccc|cccccc}
\toprule
\multirow{2}{*}{\textbf{Method}} &
\multicolumn{6}{c|}{\textbf{Overall}} &
\multicolumn{6}{c|}{\textbf{Seen}} &
\multicolumn{6}{c}{\textbf{Unseen}} \\
\cmidrule(lr){2-7} \cmidrule(lr){8-13} \cmidrule(lr){14-19}
& \cellcolor{spatial}{$\mathcal{J}\&\mathcal{F}$} & \cellcolor{spatial}{$\mathcal{J}\&\mathcal{F}_e$} & \cellcolor{spatial}{$\mathcal{J}\&\mathcal{F}_e^S$} & \cellcolor{temporal}{tIoU} & \cellcolor{spatiotemporal}{vIoU} & \cellcolor{spatiotemporal}{$\mathcal{J}\&\mathcal{F}_v$}
& \cellcolor{spatial}{$\mathcal{J}\&\mathcal{F}$} & \cellcolor{spatial}{$\mathcal{J}\&\mathcal{F}_e$} & \cellcolor{spatial}{$\mathcal{J}\&\mathcal{F}_e^S$} & \cellcolor{temporal}{tIoU} & \cellcolor{spatiotemporal}{vIoU} & \cellcolor{spatiotemporal}{$\mathcal{J}\&\mathcal{F}_v$}
& \cellcolor{spatial}{$\mathcal{J}\&\mathcal{F}$} & \cellcolor{spatial}{$\mathcal{J}\&\mathcal{F}_e$} & \cellcolor{spatial}{$\mathcal{J}\&\mathcal{F}_e^S$} & \cellcolor{temporal}{tIoU} & \cellcolor{spatiotemporal}{vIoU} & \cellcolor{spatiotemporal}{$\mathcal{J}\&\mathcal{F}_v$} \\
\midrule
\emph{Empty prediction}
& \cellcolor{lightgray}\emph{83.12} & \emph{0.0} & \emph{0.0} & \emph{0.0} & \emph{0.0} & \emph{0.0}
& \cellcolor{lightgray}\emph{82.54} & \emph{0.0} & \emph{0.0} & \emph{0.0} & \emph{0.0} & \emph{0.0}
& \cellcolor{lightgray}\emph{86.73} & \emph{0.0} & \emph{0.0} & \emph{0.0} & \emph{0.0} & \emph{0.0} \\
\midrule
ReferFormer {\tiny [CVPR'22]}
& \cellcolor{lightgray}43.24 & 32.95 & 13.92 & 22.05 & 8.75 & 16.97
& \cellcolor{lightgray}43.04 & 33.97 & 14.07 & 22.61 & 9.18 & 17.70
& \cellcolor{lightgray}44.50 & 26.66 & 12.77 & 18.63 & 6.06 & 12.45 \\
ReferDINO {\tiny [ICCV'25]}
& \cellcolor{lightgray}58.07 & \underline{44.64} & \underline{23.50} & 25.26 & \underline{15.78} & \textbf{23.69}
& \cellcolor{lightgray}58.11 & \underline{45.81} & \underline{24.03} & 25.94 & \textbf{16.53} & \textbf{24.91}
& \cellcolor{lightgray}57.82 & \underline{37.37} & \underline{19.73} & 21.05 & 11.17 & 16.12 \\
SAMWISE {\tiny [CVPR'25]}
& \cellcolor{lightgray}\textbf{72.70} & 19.96 & 8.92 & 17.10 & 9.87 & 17.78
& \cellcolor{lightgray}\textbf{72.47} & 20.82 & 8.81 & 17.68 & 10.50 & 18.94
& \cellcolor{lightgray}\underline{74.16} & 14.64 & 9.67 & 13.49 & 5.97 & 10.62 \\
GLUS {\tiny [CVPR'25]}
& \cellcolor{lightgray}49.50 & 38.02 & 17.36 & 23.48 & 10.81 & 17.39
& \cellcolor{lightgray}48.91 & 38.44 & 17.06 & 24.02 & 11.03 & 17.78
& \cellcolor{lightgray}53.11 & 35.46 & 19.47 & 20.12 & 9.47 & 14.99 \\
ReferMo {\tiny [CVPR'26]}
& \cellcolor{lightgray}\underline{69.71} & 31.02 & 14.66 & 23.05 & 14.27 & 21.61
& \cellcolor{lightgray}\underline{69.43} & 31.62 & 14.72 & 23.11 & 14.50 & 21.98
& \cellcolor{lightgray}71.41 & 27.29 & 14.20 & \underline{22.70} & \underline{12.85} & \textbf{19.30} \\
SAM3 {\tiny [ICLR'26]}
& \cellcolor{lightgray}68.05 & 36.01 & 20.77 & \underline{25.43} & 14.46 & 20.61
& \cellcolor{lightgray}66.73 & 37.16 & 21.32 & \underline{26.67} & 15.24 & 21.50
& \cellcolor{lightgray}\textbf{76.24} & 28.91 & 16.75 & 17.74 & 9.66 & 15.12 \\
\textbf{\ourmethod (Ours)}
& \cellcolor{lightgray}59.32 & \textbf{47.04} & \textbf{24.90} & \textbf{26.37} & \textbf{16.01} & \underline{23.48}
& \cellcolor{lightgray}59.49 & \textbf{47.62} & \textbf{24.71} & \textbf{26.87} & \underline{16.52} & \underline{24.32}
& \cellcolor{lightgray}58.24 & \textbf{43.41} & \textbf{26.26} & \textbf{23.25} & \textbf{12.89} & \underline{18.31} \\
\bottomrule
\end{tabular}%
}
\end{table*}

\subsection{Fine-grained state analysis}
\label{supp:per-state}

\noindent\textbf{State-wise performance analysis.}
\begin{figure}[t]
    \centering
    \includegraphics[width=1.0\linewidth]{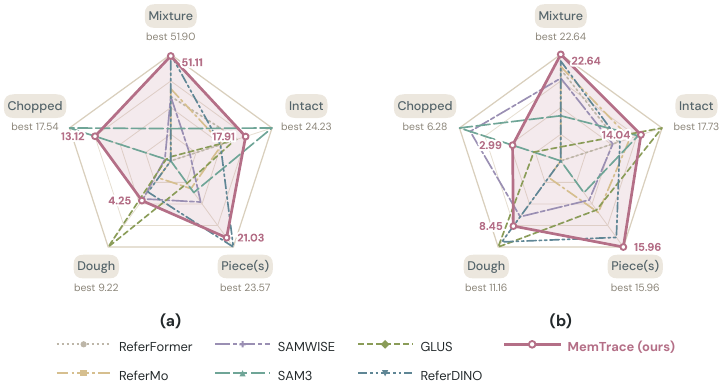}
    \vspace{-15pt}
    \caption{
    \textbf{State-wise comparison of seven methods across five ingredient states.} 
    (a) State-level $\mathcal{J}\&\mathcal{F}_e^S$ and (b) state-level tIoU, macro-averaged over ingredient--state tracks. Each axis is normalized by the highest score for that state, shown below its name. Vertex labels indicate the unnormalized scores of \ourmethod.}

    \label{fig:supp_per-state-rader}
\end{figure}
Fig.~\ref{fig:supp_per-state-rader} compares seven methods across five representative ingredient states: \emph{intact}, \emph{pieces}, \emph{chopped}, \emph{dough}, and \emph{mixture}, covering 75.1\% of target-present state frames in \ourbenchmark. 
We evaluate state-level $\mathcal{J}\&\mathcal{F}_e^S$ and state-level tIoU, both macro-averaged over ingredient--state tracks. 
\ourmethod ranks second in segmentation across all five states, outperforming ReferDINO~\cite{liang2025referdino} on \emph{intact} and \emph{chopped}.
For \emph{mixture}, \ourmethod achieves comparable segmentation performance to ReferDINO~\cite{liang2025referdino} (51.11 vs.\ 51.90) but higher tIoU (22.64 vs.\ 21.22), with a paired video-level bootstrap 95\% confidence interval of $[0.35, 2.71]$ for the tIoU difference. It also achieves the highest tIoU on \emph{pieces}.

\noindent\textbf{Segmentation on frames with newly observed states.}
We select frames satisfying $\mathcal S_t^{+} \setminus \mathcal S_{p(t)}^{+} \neq \varnothing$, where $\mathcal S_t^{+}$ denotes the annotated states of the target ingredient at frame $t$ (\cref{eq:iou_supervise}) and $p(t)$ is the preceding valid ground-truth observation.
This criterion also includes state reappearances. We exclude fully unknown frames, partially annotated frames without positive states, and the first valid observation, yielding 1,689 query--frame observations across 268 validation queries. Table~\ref{tab:transformation_frames} reports ingredient $\mathcal{J}\&\mathcal{F}_e$ and state $\mathcal{J}\&\mathcal{F}_e^S$, with the latter evaluated over all annotated states present in the selected frames. \ourmethod achieves the highest scores on both metrics, outperforming ReferDINO~\cite{liang2025referdino} by 0.72 and 1.22 points, respectively. These results indicate improved ingredient and state-level segmentation on frames with newly observed states.

\begin{table}[t]
\centering
\small
\caption{\textbf{Segmentation on frames with newly observed ingredient states.}
Best and second-best results are \textbf{bold} and \underline{underlined}, respectively.}
\label{tab:transformation_frames}
\begin{tabular}{lcc}
\toprule
Method
& $\mathcal{J}\&\mathcal{F}_e \uparrow$
& $\mathcal{J}\&\mathcal{F}_e^{S} \uparrow$ \\
\midrule
ReferFormer & 32.59 & 14.02 \\
ReferDINO  & \underline{35.84} & \underline{19.86} \\
SAMWISE    & 21.63 & 10.73 \\
GLUS       & 15.30 & 6.77 \\
ReferMo    & 20.40 & 10.57 \\
SAM3       & 27.92 & 14.70 \\
\midrule
\ourmethod & \textbf{36.56} & \textbf{21.08} \\
\bottomrule
\end{tabular}
\end{table}

\begin{figure*}[t]
    \centering
    \includegraphics[width=1.0\linewidth]{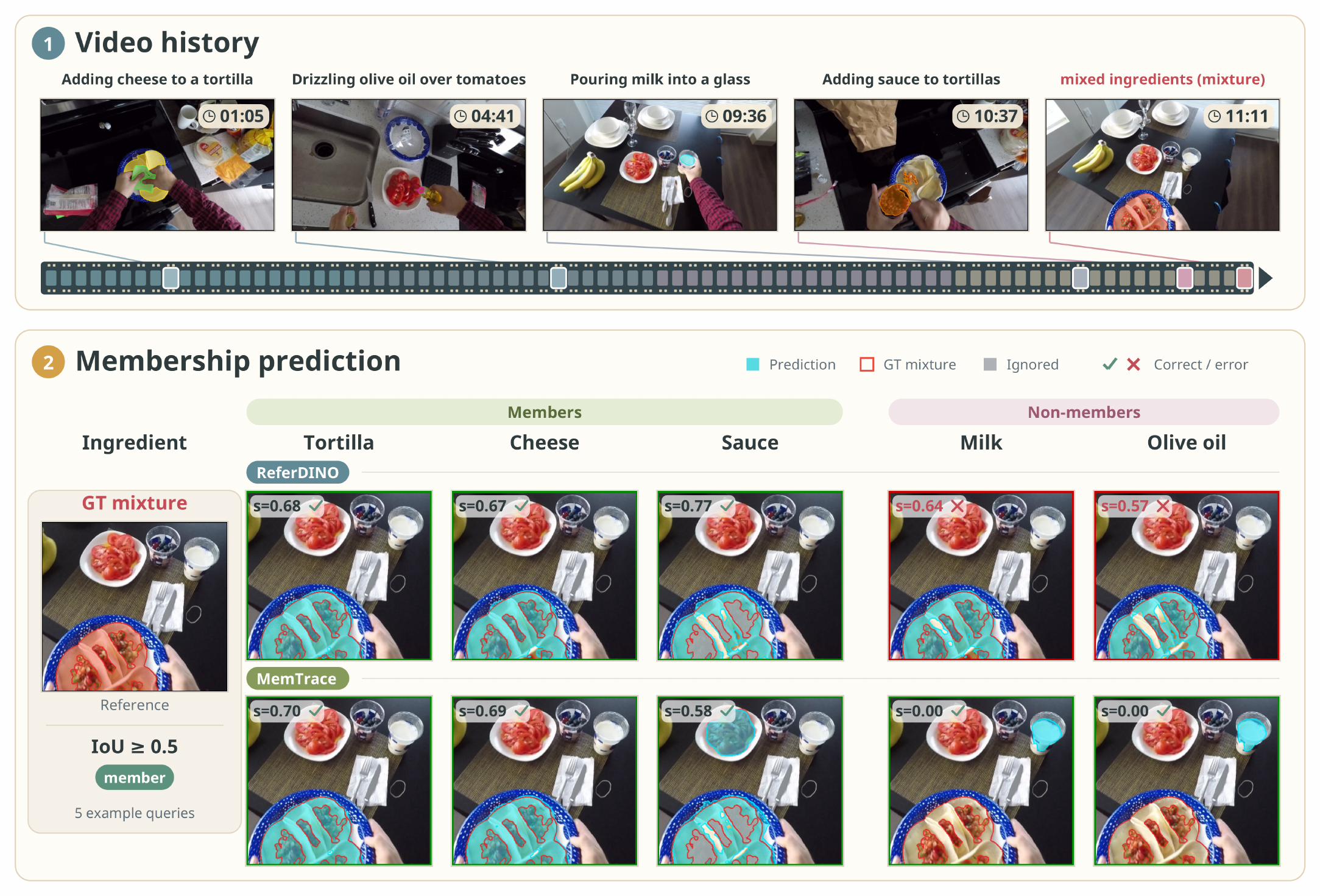}
    \vspace{-15pt}
  \caption{\textbf{\textit{Mixture} membership evaluation.} \textbf{Top:} Video history provides evidence for verifying ingredient membership at $t^*$, the last annotated \textit{mixture} frame. The action descriptions summarize the illustrated observations and are not provided to the models. \textbf{Bottom:} Ingredient masks predicted by ReferDINO~\cite{liang2025referdino} and \ourmethod. }
  \label{fig:membership_process}
\end{figure*}

\begin{figure}[t]
    \centering
    \includegraphics[width=0.9\linewidth]{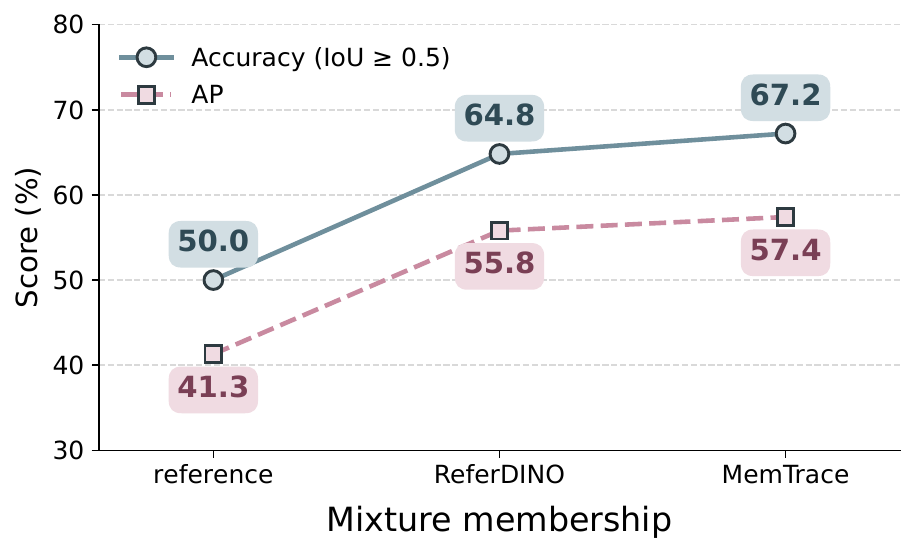}
    \vspace{-15pt}
  \caption{\textbf{Quantitative results for \textit{mixture} membership prediction.} Membership accuracy uses an IoU threshold of 0.5, while AP evaluates continuous membership scores. Reference values indicate random-guessing accuracy (50\%) and member prevalence (41.3\%) for AP.}
  \label{fig:membership}
\end{figure}

\noindent\textbf{Mixture membership evaluation.}
We evaluate mixture membership from predicted ingredient masks.
As illustrated in Fig.~\ref{fig:membership_process}, for each validation video containing an annotated \textit{mixture}, we select the last annotated frame containing a mixture, $t^*$, and evaluate each \textit{mixture} in that frame independently. 
A target ingredient is labeled as a member if the \ourbenchmark annotations associate it with the evaluated mixture mask at $t^*$, and as a non-member otherwise.
Its membership score is the IoU between its predicted mask at $t^*$ and the ground-truth mixture mask, ignoring annotated regions of that ingredient outside the evaluated mixture.
We report membership accuracy at an IoU threshold of 0.5 and threshold-free membership AP. Ground-truth masks achieve 100\% on both metrics. 
We use random-guessing accuracy (50\%) and member prevalence (41.3\%) as references for accuracy and AP, respectively. Fig.~\ref{fig:membership_process} shows that \ourmethod correctly identifies all three mixture members while rejecting two non-members, both incorrectly classified by ReferDINO~\cite{liang2025referdino}. As shown in \cref{fig:membership}, \ourmethod achieves 67.2\% accuracy and 57.4\% AP, compared with 64.8\% and 55.8\% for ReferDINO~\cite{liang2025referdino}. 

\subsection{Presence and Memory Analysis}
\label{supp:presence}

\begin{figure}[t]
    \centering
    \includegraphics[width=0.9\linewidth]{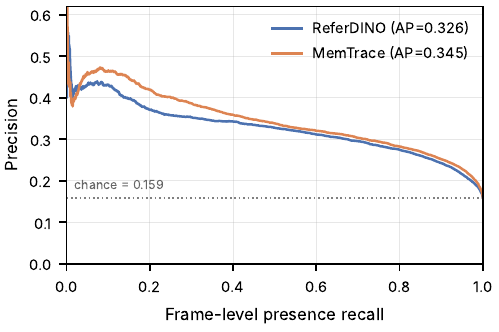}
    \vspace{-15pt}
    \caption{\textbf{Presence precision--recall curves.}
    AP is computed over all validation query--frame pairs, and the dotted line indicates positive prevalence.}
    \label{fig:supp_presence_tradeoff}
\end{figure}

\noindent\textbf{Presence--segmentation trade-off.}
We compare \ourmethod with ReferDINO using threshold-independent presence metrics and segmentation at matched pooled recall.
Presence scores are defined as the maximum object probability over spatially valid queries, reproducing the original empty/non-empty decisions across all 65,666 evaluated query--frame pairs. At each threshold, masks are regenerated using the original query-selection and merging procedure.
As shown in Fig.~\ref{fig:supp_presence_tradeoff} and Table~\ref{tab:presence_threshold_free}, \ourmethod achieves higher pooled and query-macro presence AP, AUROC, and pre-gate state classification scores.
At matched pooled recalls of 70\%, 80\%, and 90\%, \ourmethod achieves higher query-macro recall and fewer completely missed video--ingredient queries (Table~\ref{tab:presence_tradeoff}).
FPR is also lower on target-absent frames at all three operating points.

Ingredient $\mathcal{J}\&\mathcal{F}_e$ improves at 70\% and 80\% recall but decreases at 90\%, whereas state $\mathcal{J}\&\mathcal{F}_e^S$ and ingredient vIoU improve at all three operating points.
The higher query-macro recall and fewer missed queries suggest that broader target coverage contributes to the query-macro segmentation gains, despite lower frame-pooled mask quality on target-present frames jointly detected by both methods (Table~\ref{tab:common_detected}).
At the default threshold of 0.2, \ourmethod produces fewer non-empty predictions (47.16\% vs.\ 49.68\%) with comparable pooled recall (82.20\% vs.\ 83.14\%). All matched-recall thresholds are selected retrospectively on validation data for diagnostic purposes.

\begin{table}[t]
\centering
\small
\setlength{\tabcolsep}{4pt}

\caption{\textbf{Threshold-independent presence and state classification.}
Evaluation covers 65,666 query--frame pairs, including 10,456 positives. AP$_{\mathrm{pool}}$ pools all pairs, while AP$_{\mathrm{query}}$ averages AP across video--ingredient queries. AUROC measures presence discrimination across thresholds. State mAP averages classification AP across states and ingredient categories, while State F1-Max averages the maximum F1 along each state's precision--recall curve. Both state metrics use pre-gate scores without object-presence thresholding.}
\resizebox{\linewidth}{!}{
\begin{tabular}{lccccc}
\toprule
Method & AP$_\text{pool}\uparrow$ & AP$_\text{query}\uparrow$ & AUROC$\uparrow$ & State mAP$\uparrow$ & State F1-Max$\uparrow$ \\
\midrule
ReferDINO & 0.326 & 0.380 & 0.757 & 18.58 & 26.95 \\
MemTrace  & \textbf{0.345} & \textbf{0.403} & \textbf{0.771} & \textbf{20.34} & \textbf{29.26} \\
\midrule
$\Delta$ & $+$0.019 & $+$0.024 & $+$0.014 & $+$1.76 & $+$2.31 \\
\bottomrule
\end{tabular}
\label{tab:presence_threshold_free}
}
\end{table}

\begin{table}[t]
\centering
\small
\setlength{\tabcolsep}{5pt}
\caption{\textbf{Presence and segmentation at matched pooled recall.}
Each method independently uses the highest threshold $\tau$ achieving the target pooled recall. $R_{\mathrm{pool}}$ and $R_{\mathrm{query}}$ denote pooled and query-macro recall, respectively. $n_0$ counts queries with no detected target-present frames, and FPR measures non-empty predictions on target-absent frames. Segmentation metrics follow the query-macro evaluation protocol, with vIoU computed for the target ingredient. Thresholds are selected retrospectively on the validation set for diagnostic purposes.}
\resizebox{\linewidth}{!}{
\begin{tabular}{llcccccccc}
\toprule
Target & Method & $\tau$ & $R_\text{pool}$ & $R_\text{query}\uparrow$ & $n_0\downarrow$ & FPR$\downarrow$ & $\mathcal{J}\&\mathcal{F}_e\uparrow$ & $\mathcal{J}\&\mathcal{F}_e^S\uparrow$ & vIoU$\uparrow$ \\
\midrule
\multirow{3}{*}{70\%}
 & ReferDINO & 0.2363 & 70.01 & 58.09 & 38 & 31.64 & 35.09 & 16.92 & 15.46 \\
 & MemTrace  & 0.2266 & 70.01 & \textbf{62.89} & \textbf{28} & \textbf{30.40} & \textbf{36.59} & \textbf{17.95} & \textbf{15.55} \\
 & $\Delta$  & -- & $+$0.00 & $+$4.80 & $-$10 & $-$1.24 & $+$1.50 & $+$1.02 & $+$0.09 \\
\midrule
\multirow{3}{*}{80\%}
 & ReferDINO & 0.2102 & 80.00 & 68.50 & 24 & 39.95 & 39.38 & 19.49 & 14.94 \\
 & MemTrace  & 0.2057 & 80.00 & \textbf{73.89} & \textbf{15} & \textbf{38.46} & \textbf{40.86} & \textbf{21.78} & \textbf{15.07} \\
 & $\Delta$  & -- & $+$0.00 & $+$5.39 & $-$9 & $-$1.49 & $+$1.48 & $+$2.29 & $+$0.13 \\
\midrule
\multirow{3}{*}{90\%}
 & ReferDINO & 0.1723 & 90.01 & 81.36 & 9 & 53.23 & \textbf{43.14} & 22.91 & 13.02 \\
 & MemTrace  & 0.1708 & 90.01 & \textbf{84.35} & \textbf{7} & \textbf{50.64} & 42.36 & \textbf{25.49} & \textbf{13.17} \\
 & $\Delta$  & -- & $+$0.00 & $+$2.99 & $-$2 & $-$2.59 & $-$0.79 & $+$2.57 & $+$0.15 \\
\bottomrule
\end{tabular}
\label{tab:presence_tradeoff}
}
\end{table}

\begin{table}[t]
\centering
\small
\setlength{\tabcolsep}{4pt}
\caption{\textbf{Ingredient mask quality on jointly detected target-present frames.} Frame-pooled segmentation scores are computed on frames where both methods predict non-empty masks. This evaluation compares spatial mask quality on a shared detected subset using frame pooling, while Table~\ref{tab:presence_tradeoff} reports query-macro segmentation scores.
}
\begin{tabular}{lccccc}
\toprule
Target & Frames & Method & $\mathcal{J}$ & $\mathcal{F}$ & $\mathcal{J}\&\mathcal{F}$ \\
\midrule
\multirow{2}{*}{70\%} & \multirow{2}{*}{6{,}407} & ReferDINO & 65.06 & 69.41 & 67.23 \\
 & & MemTrace & 62.87 & 67.55 & 65.21 \\
\midrule
\multirow{2}{*}{80\%} & \multirow{2}{*}{7{,}617} & ReferDINO & 61.22 & 66.45 & 63.83 \\
 & & MemTrace & 59.17 & 64.78 & 61.98 \\
\midrule
\multirow{2}{*}{90\%} & \multirow{2}{*}{8{,}977} & ReferDINO & 56.10 & 62.41 & 59.25 \\
 & & MemTrace & 53.87 & 60.32 & 57.10 \\
\bottomrule
\end{tabular}
\label{tab:common_detected}
\end{table}

\begin{table}[t]
    \centering
    \small
    \setlength{\tabcolsep}{7pt}
    \renewcommand{\arraystretch}{1.08}
    \caption{
        \textbf{State-wise effects of inference-time memory reading.}
        We compare the same \ourmethod checkpoint with memory reading
        disabled (OFF) and enabled (ON).
        Scores are state-wise $\mathcal{J}\&\mathcal{F}_e^S$ (\%),
        averaged over query--state pairs, and
        $\Delta = \mathrm{ON} - \mathrm{OFF}$ is measured in percentage points.
        We show all states with positive point estimates and include
        \emph{intact} for comparison.
        Confidence intervals are obtained from 10,000 paired bootstrap
        resamples clustered by video.
    }
    \label{tab:memory_statewise}
    \begin{tabular}{lrrrl}
    \toprule
    State & OFF & ON & $\Delta$ & 95\% CI \\
    \midrule
    \textbf{Mixture} & \textbf{48.62} & \textbf{51.11} & $\mathbf{+2.49}$ & $\mathbf{[+1.26,\,+4.12]}$ \\
    Chopped & 6.27 & 13.12 & $+6.86$ & $[0.00,\,+18.19]$ \\
    Pizza & 17.12 & 18.62 & $+1.50$ & $[+1.08,\,+2.10]$ \\
    Sliced& 0.34 & 0.54 & $+0.20$ & $[-0.03,\,+0.62]$ \\
    Dough  & 4.07 & 4.25 & $+0.18$ & $[-1.59,\,+0.76]$ \\
    \midrule
    Intact & 19.19 & 17.91 & $-1.29$ & $[-2.08,\,-0.56]$ \\
    \bottomrule
    \end{tabular}
\end{table}

\noindent\textbf{State-wise effects of memory reading.}
Table~\ref{tab:memory_statewise} compares inference with memory reading enabled and disabled using the same \ourmethod checkpoint. Memory reading improves \emph{mixture} segmentation by 2.49 points (95\% CI $[1.26, 4.12]$) across 125 query--state pairs from 24 videos. This improvement is accompanied by a 3.50-point increase in correct-state coverage and a 2.80-point reduction in ingredient-covered regions lacking the correct state prediction.
Positive point estimates are also observed for \emph{chopped}, \emph{pizza}, \emph{sliced}, and \emph{dough}. 
For \textit{intact}, the change is $-1.29$ points (95\% CI [$-2.08$, $-0.56$]), while the aggregate change across all states is $+0.03$ points (95\% CI [$-0.50$, $0.64$]).
These results show that the effect of memory reading varies across ingredient states, with improved segmentation of \textit{mixture}.
We further evaluate mixture-positive frames with standalone ingredient annotations (non-mixture regions associated solely with the target ingredient) in earlier frames but none in the current frame.
This subset comprises 3,943 query--frame pairs across 118 ingredient tracks, accounting for 93.59\% of mixture-positive observations. Memory reading improves $\mathcal{J}\&\mathcal{F}_e^S$ by 2.23 points (95\% CI $[1.05, 3.79]$), accompanied by a 3.17-point increase in correct-state coverage and a 2.54-point reduction in incorrect-state coverage. Ingredient-level $\mathcal{J}\&\mathcal{F}_e$ and ingredient coverage increase by 0.67 and 0.63 points, respectively, with confidence intervals including zero. As the presence branch precedes memory fusion, the frame-level presence probability $p_t$ remains identical in both settings. These results suggest that memory reading primarily aids state disambiguation when standalone ingredient annotations are unavailable in the current frame.



\begin{table}[!t]
\centering
\scriptsize
\setlength{\tabcolsep}{5pt}
\renewcommand{\arraystretch}{1.12}
\caption{\textbf{SAS-only versus \ourmethod at matched pooled recall.}
We report \ourmethod minus SAS-only in percentage points, with 95\% confidence intervals shown below each estimate. 
Intervals are computed using 10,000 paired bootstrap replicates over the validation split, with fixed thresholds.}
\label{tab:supp_sas_sgm_matched}
\resizebox{\linewidth}{!}{
\begin{tabular}{c|rrrrrr}
\toprule
Recall & $\Delta$FPR & $\Delta\mathcal{J}\&\mathcal{F}_e$
& $\Delta\mathcal{J}\&\mathcal{F}_e^S$
& $\Delta$tIoU & $\Delta$vIoU
& $\Delta\mathcal{J}\&\mathcal{F}_v$ \\
\midrule
70\% & -4.33 & -1.17 & +0.47 & +2.20 & +0.55 & +0.60 \\
     & $[-5.84,-2.50]$ & $[-3.03,0.51]$ & $[-1.06,1.87]$
     & $[1.28,3.12]$ & $[-0.03,1.13]$ & $[-0.26,1.38]$ \\
80\% & -6.39 & -1.87 & +1.39 & +3.12 & +0.88 & +0.98 \\
     & $[-8.01,-4.28]$ & $[-3.38,-0.50]$ & $[-0.25,2.93]$
     & $[2.27,4.14]$ & $[0.38,1.41]$ & $[0.17,1.76]$ \\
90\% & -8.06 & -4.53 & +0.33 & +2.85 & +0.66 & +0.41 \\
     & $[-9.84,-6.05]$ & $[-6.07,-3.18]$ & $[-1.56,2.14]$
     & $[2.12,3.77]$ & $[0.13,1.23]$ & $[-0.33,1.23]$ \\
\bottomrule
\end{tabular}
}
\end{table}

\noindent\textbf{Ablation at matched recall.}
The component ablation in Table~\ref{tab:ablation_modules} evaluates SAS and SGM as complete modules.
We further compare SAS-only and \ourmethod (SAS and SGM) at matched pooled recalls of 70\%, 80\%, and 90\%  (Table~\ref{tab:supp_sas_sgm_matched}). Each variant independently selects a threshold to achieve the target recall, allowing us to assess whether temporal localization gains persist beyond threshold adjustment.
Across all three operating points, \ourmethod reduces FPR on target-absent frames and improves tIoU, with paired video-level bootstrap 95\% confidence intervals excluding zero for both metrics.
At 80\% recall, FPR decreases by 6.39 points and tIoU improves by 3.12 points; vIoU and $\mathcal{J}\&\mathcal{F}_v$ also improve by 0.88 and 0.98 points, respectively.
The corresponding change in ingredient $\mathcal{J}\&\mathcal{F}_e$ is $-1.87$ points.
State $\mathcal{J}\&\mathcal{F}_e^S$ improves numerically at all three operating points, although its confidence intervals include zero. These results support improved temporal localization and fewer false positives from adding SGM at matched pooled recall.
Thresholds are selected retrospectively on validation data and held fixed during bootstrap evaluation.

\section{Qualitative analysis of ingredient tracing}
\label{supp:qualitative}

\begin{figure*}[!tp]
    \centering
    \includegraphics[width=1.0\linewidth]{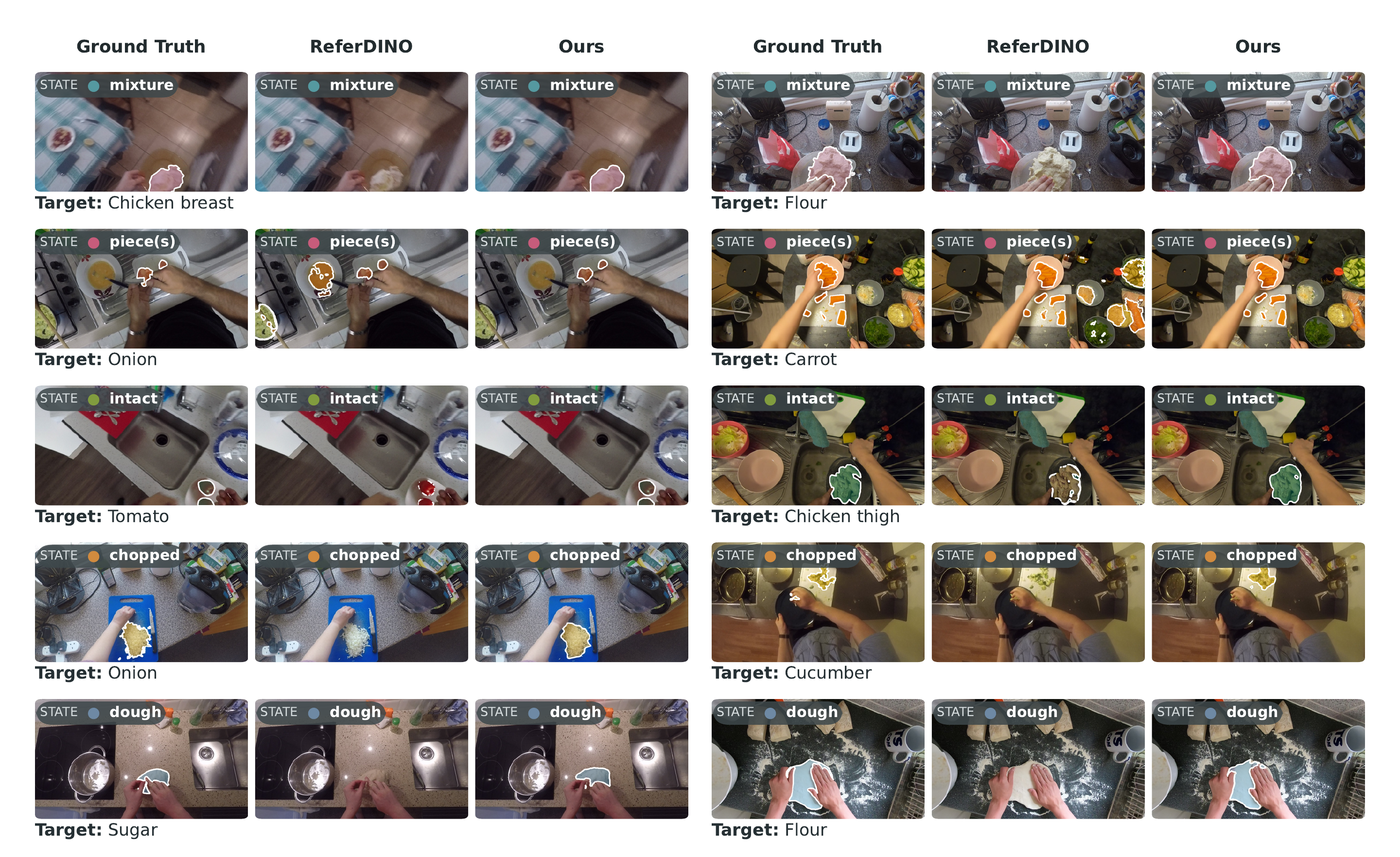}
    \caption{
    \textbf{Per-state qualitative results.} 
    Comparison of ReferDINO and \ourmethod across five ingredient states: \emph{mixture}, \emph{piece(s)}, \emph{intact}, \emph{chopped}, and \emph{dough}. Each state includes two target ingredients, with ground-truth and predicted state-specific masks overlaid on RGB frames.
}
    \label{fig:supp_per-state}
\end{figure*}

\noindent\textbf{Per-state qualitative results.}
Fig.~\ref{fig:supp_per-state} presents qualitative comparisons across five ingredient states: \emph{mixture}, \emph{piece(s)}, \emph{intact}, \emph{chopped}, and \emph{dough}. Compared with ReferDINO, \ourmethod produces segmentation masks that more closely align with the ground truth across different ingredient states. In particular, \ourmethod suppresses spurious regions in the onion and carrot examples and recovers target regions missed by ReferDINO for chicken breast and chicken thigh. These results illustrate the effectiveness of \ourmethod in localizing ingredients across different states.

\begin{figure*}[t]
    \centering
    \includegraphics[width=1.0\linewidth]{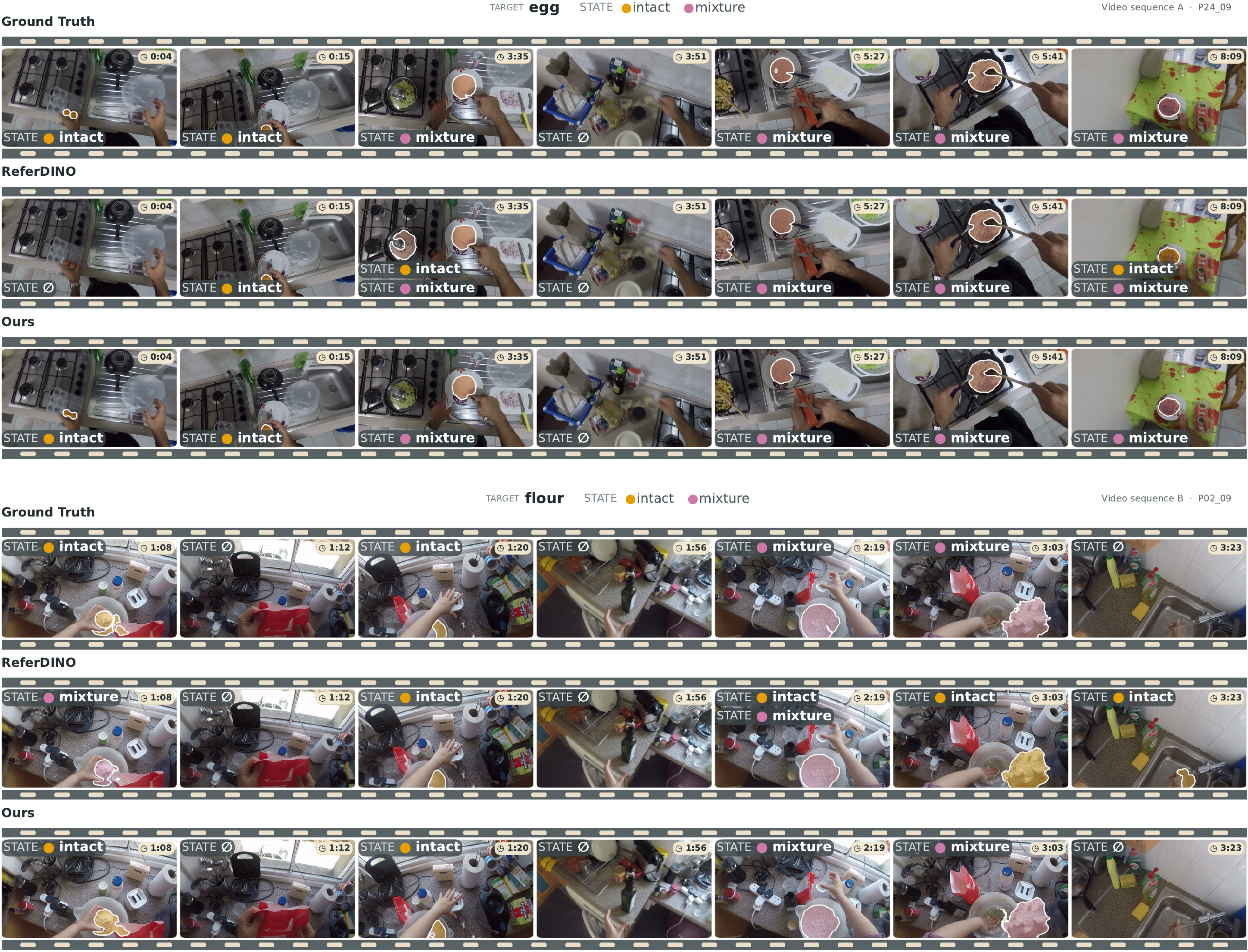}
    \vspace{-15pt}
    \caption{
    \textbf{Qualitative analysis of long-term ingredient tracing.} 
    Comparison of ReferDINO and \ourmethod on egg (top) and flour (bottom) sequences, each showing seven representative timestamps. Ground-truth and predicted state-specific masks are overlaid on RGB frames. Orange and pink indicate \emph{intact} and \emph{mixture}, respectively, while $\varnothing$ denotes an empty ingredient mask.
}
    \label{fig:supp_ingredient-tracing}
\end{figure*}

\noindent\textbf{Long-term ingredient tracing.}
Fig.~\ref{fig:supp_ingredient-tracing} compares \ourmethod with ReferDINO on two long egocentric sequences featuring egg and flour. For egg, \ourmethod reduces missed detections and state confusion while tracking the ingredient from \emph{intact} to \emph{mixture}. For flour, ReferDINO incorrectly predicts \emph{intact} after the ingredient transforms into \emph{mixture} and produces a false positive on a target-absent frame. In contrast, \ourmethod correctly identifies the mixture state and predicts an empty mask on that frame.

\begin{figure*}[t]
    \centering
    \includegraphics[width=1.0\linewidth]{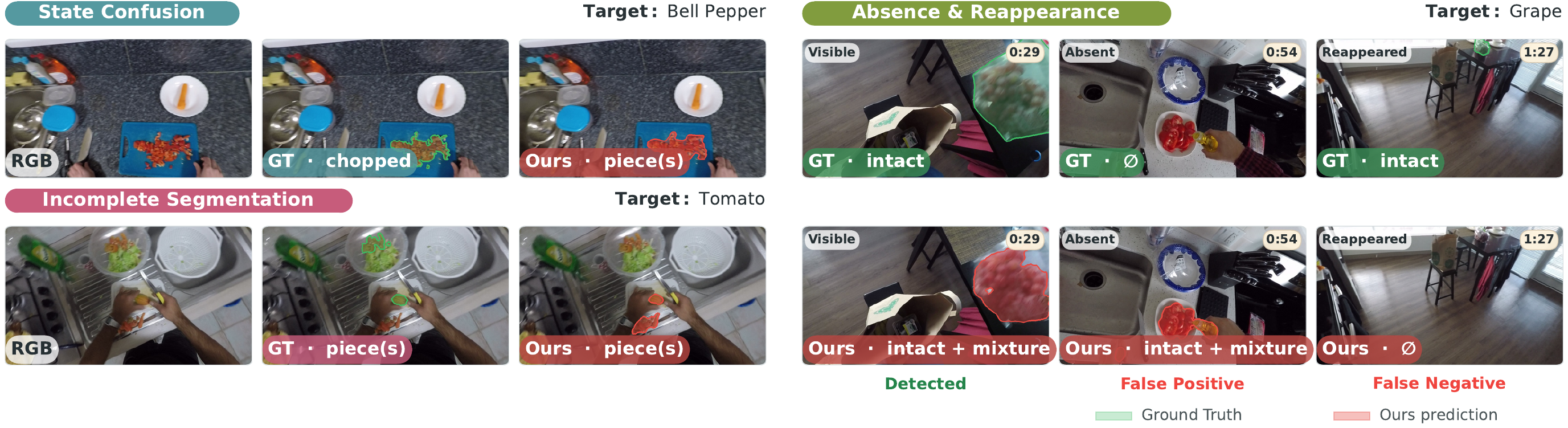}
    \vspace{-15pt}
    \caption{
    \textbf{Failure cases of \ourmethod.} Three representative failure modes: state confusion, incomplete segmentation, and errors in target absence and reappearance. Green and red overlays denote ground-truth and predicted masks, respectively.
}
    \label{fig:supp_failure-analysis}
\end{figure*}

\noindent\textbf{Failure cases.}
Fig.~\ref{fig:supp_failure-analysis} illustrates three common failures. First, visually similar states can cause confusion, as chopped bell pepper is misclassified as \emph{piece(s)}. Second, fragmented ingredients may be incompletely segmented, as shown by the missed tomato pieces. Finally, the grape sequence reveals errors in temporal presence prediction, with false positives on target-absent frames and missed detections upon reappearance.

\end{document}